\documentclass[11pt,a4paper]{article}
\usepackage[utf8]{inputenc}
\usepackage[T1]{fontenc}
\usepackage{lmodern}
\usepackage[margin=2.5cm]{geometry}
\usepackage{amsmath,amssymb,amsthm,bm}
\usepackage{graphicx}
\usepackage{booktabs}
\usepackage{multirow}
\usepackage{array}
\usepackage{caption}
\usepackage{subcaption}
\usepackage{xcolor}
\usepackage{cite}
\usepackage[hidelinks]{hyperref}
\usepackage{xurl}
\usepackage{microtype}

\graphicspath{{TWI/}}
\renewcommand{\Re}{\operatorname{Re}}
\renewcommand{\Im}{\operatorname{Im}}
\newcommand{\att}{\mathrm{att}}
\newcommand{\repoaddr}{https://github.com/serious017/twi-lm}
\newcommand{\repo}{\href{\repoaddr}{\texttt{github.com/\allowbreak serious017/\allowbreak twi-lm}}}
\newtheorem{proposition}{Proposition}

\title{\textbf{Temporal Wave Intelligence: Damped Complex Resonators and Phase-Coherent Attention for Language Models Without Positional Embeddings}}

\author{
Dejan Dodi\'{c}$^{1}$\thanks{Corresponding author.}, Sr\dj{}an Jovkovi\'{c}$^{2}$ and Dejan Blagojevi\'{c}$^{2}$\\[4pt]
\small $^{1}$Edukom -- Association for Education, Communications, and Modern Technologies, Vranje, Serbia\\
\small $^{2}$Independent researcher, Ni\v{s}, Serbia\\[2pt]
\small \texttt{dejan.dodic@edukom.co.rs}
}
\date{}

\begin{document}
\maketitle

\begin{abstract}
Positional encodings of Transformers either fail beyond the training length or impose one fixed distance penalty on every input. We introduce Temporal Wave Intelligence (TWI), a decoder without positional embeddings. Each block feeds the sequence through damped complex resonators with token-dependent memory and then through an attention layer whose queries and keys are built from the amplitude and phase of the resonator state. A distance penalty with an input-dependent horizon folds exactly into the dot product, so TWI runs on an unmodified FlashAttention kernel at 4 to 8\% extra cost. We compared TWI with ALiBi, KERPLE, FIRE, RoPE, YaRN and the Forgetting Transformer (FoX) at 13M to 350M parameters, training on 512-token sequences under equal time and equal steps. TWI has the lowest perplexity from 512 to 8192 tokens at 13M, 31M and 125M, except against FoX at 8192 tokens at 13M. At 125M with equal steps it leads ALiBi by 4.2\% at 512 tokens and stays ahead at 32{,}768 tokens. At 350M it is within 0.5\% of ALiBi inside the training length and 2.5 to 2.9\% better beyond it. It matches ALiBi on four zero-shot tasks, lowers LAMBADA perplexity by 11.8\% and gives a hidden passkey a higher probability. Pre-registered ablations show that the gain comes from the resonator phase together with the query-dependent horizon. Without the phase, perplexity at 8192 tokens rises by 13.6 to 19.8\%. A resonator in front of ALiBi attention does not reproduce it. The advantage appears after about two training tokens per parameter. We then add two small changes, resonator channels that hold a value until a later token overwrites it and a length-aware sharpness of the content score. At 125M with equal steps the extended model is 5.4 to 6.8\% below ALiBi and 2.5 to 3.2\% below the first version of TWI, with two seeds. We finally trained models of one billion parameters at 3.6 tokens per parameter, once each. The extended model has the lowest perplexity at 4096 and 8192 tokens, 0.7 to 1.3\% below ALiBi and 8 to 16\% below RoPE with YaRN. At 16{,}384 tokens it is level with ALiBi. RoPE is best at 512 tokens and RoPE with YaRN retrieves the passkey far more often than any other model.
\end{abstract}


\section{Introduction}\label{sec:intro}

Self-attention is permutation invariant \cite{vaswani17}. To model language it has to be told where each token sits. The way this is done decides how a model behaves on inputs longer than those it was trained on. Learned and sinusoidal absolute embeddings fail almost immediately beyond the training length \cite{press22}. Relative schemes \cite{shaw18,dai19,raffel20} and rotary embeddings \cite{su24} work better inside the training window but their perplexity still explodes outside it, so long-context use of RoPE models relies on interpolation and rescaling tricks applied after training \cite{chen23pi,peng24yarn}. ALiBi \cite{press22} took another route. It uses no embedding at all, only a linear penalty on query-key distance with a fixed slope per head. Its successors replace the line by a learned kernel \cite{chi22,chi23} or by a learned function of normalized distance \cite{li24fire}. A separate line of work removes positional information altogether and lets the causal mask carry it \cite{haviv22,kazemnejad23}. Recent proposals make position depend on content, either by counting gated events \cite{golovneva24}, by accumulating data-dependent transformations \cite{yang25path} or by a data-dependent forget gate on the attention logits \cite{lin25fox}.

All of these methods treat position as something added to attention from outside. Recurrent networks do the opposite, since order is a by-product of the state update. Gated recurrences \cite{hochreiter97,gers00} and modern linear state space models \cite{gu20hippo,gu22s4,gu24mamba} decide at every step how much of the past to keep. Their states, however, are compressed summaries and pure recurrent models fall behind attention on tasks that need exact recall \cite{arora24,park24}. Hybrids that stack recurrent and attention layers \cite{de24griffin,lieber24} still give their attention layers a positional encoding or none at all.

Our starting point is a physical picture. A damped oscillator driven by a signal keeps a trace of its past input whose amplitude decays with a time constant $\tau$ and whose phase advances with a period $\lambda$ \cite{french71}. A bank of such oscillators with different $\tau$ and $\lambda$ turns a sequence into a set of complex numbers whose phases encode how long ago each input arrived. If the time constant is chosen by the input itself, the bank can hold a word for a long time or forget it at once. If attention compares these complex states instead of raw embeddings, the order information sits inside the queries and keys. The model then does not need a separate positional signal.

This paper turns that picture into a working language model that we call Temporal Wave Intelligence (TWI). The work grew out of our earlier studies of GPT-2 training efficiency on different GPU architectures \cite{dodic24mbuir}, of tokenization and memory management that reduce GPU load \cite{dodic24,dodic25bnsr} and of training and fine-tuning language models on GPUs with 8 to 16~GB of memory \cite{dodic26book}. The contributions are:
\begin{enumerate}
\item A decoder block made of a damped complex resonator bank with token-dependent memory time, followed by a phase-coherent attention layer with a token-dependent distance horizon. No positional vector or rotation is added to the model. Order enters only through the phase of the recurrent state and through a relative distance term whose horizon each query chooses (Section~\ref{sec:method}).
\item Two pieces of analysis that make the resonator usable at scale, an energy normalization that makes the stationary state variance independent of $\tau$ and an AC coupling of the input without which the state covariance becomes ill conditioned by nine orders of magnitude.
\item An exact embedding of the input-dependent distance penalty into the dot product, which lets the attention run on standard causal FlashAttention \cite{dao22,dao24} with a single rounding of one scalar as the only error, together with fused Triton kernels for the recurrence.
\item A pre-registered comparison against six baselines at up to four scales under two criteria (Table~\ref{tab:matrix}), equal time and equal steps, together with a learning-rate sweep, a scan of the training budget, pre-registered ablations of the main components, an evaluation up to 32{,}768 tokens, four zero-shot downstream tasks, a passkey retrieval test and a measurement of what the resonators learn (Sections~\ref{sec:setup} and~\ref{sec:results}). The code, the pre-registration log and the training logs are public at \repo.
\item Two extensions of the block, write-and-hold resonator channels and a length-aware sharpness applied to the content part of the score only, which keeps the exact embedding valid (Sections~\ref{sec:latch} and~\ref{sec:ext}).
\end{enumerate}
Section~\ref{sec:objectives} states the research questions and Section~\ref{sec:related} reviews related work. Section~\ref{sec:discussion} discusses the findings, Section~\ref{sec:limits} lists the limitations and Section~\ref{sec:conclusion} concludes.

\section{Research objectives}\label{sec:objectives}

The study was designed around six questions.
\begin{description}
\item[RQ1.] Can a decoder without positional embeddings, in which order enters through a damped complex recurrence and a query-dependent relative horizon, match or beat Transformers with the best known extrapolating encodings when the training length is 512 tokens and evaluation runs up to 8192 tokens?
\item[RQ2.] Does the answer depend on how the comparison is made? We report both equal wall-clock time on the same GPU, which charges TWI for its extra cost and an equal number of optimizer steps, which isolates the modeling effect.
\item[RQ3.] How does the effect change with model size and with the number of training tokens per parameter?
\item[RQ4.] What do the learned memory times, periods and attention horizons look like and do they use the range the architecture offers?
\item[RQ5.] Which component carries the advantage? In particular, is it the phase of the resonator state or would any recurrent layer placed in front of a standard extrapolating attention do the same?
\item[RQ6.] Does a lower perplexity carry over to zero-shot downstream tasks and to the retrieval of a single fact hidden far back in a long context?
\end{description}
The main difficulty in answering these questions honestly is that the two families of models do not cost the same per step and do not learn at the same speed. A comparison at a single budget can therefore favor either side. This is why every claim below names its criterion and its budget.

\section{Related work}\label{sec:related}

\subsection{Positional encodings and length extrapolation}
The original Transformer added sinusoidal vectors to the input \cite{vaswani17}. Relative position representations were introduced as learned vectors per clipped distance \cite{shaw18}, extended with segment recurrence \cite{dai19} and simplified to a learned scalar bias per bucket \cite{raffel20}. Rotary embeddings rotate queries and keys by position-dependent angles so that their product depends only on the offset \cite{su24}. xPos adds an exponential decay to the rotation \cite{sun23xpos}. Rotary models do not extrapolate and the usual fixes are position interpolation \cite{chen23pi} and frequency-aware rescaling such as YaRN \cite{peng24yarn}. ALiBi \cite{press22} subtracts $m_j(t-s)$ from the logits of head $j$ with slopes fixed in a geometric sequence and showed that a model can be trained on short sequences and evaluated on much longer ones without a loss in perplexity. KERPLE generalizes the penalty to conditionally positive definite kernels and finds the logarithmic one best \cite{chi22}. Sandwich derives a similar bias from sinusoidal embeddings \cite{chi23}. FIRE learns a function of the distance divided by the query position \cite{li24fire}. Shortformer adds position only to queries and keys \cite{press21}. Training on randomized positions also helps \cite{ruoss23}. Models without any positional encoding can learn order from the causal mask \cite{haviv22} and generalize to longer inputs in some settings \cite{kazemnejad23}, but in our own runs such a model collapses beyond the training length. Content-dependent positions have appeared recently. CoPE increments position only on gated tokens \cite{golovneva24}, PaTH accumulates data-dependent Householder transforms between query and key \cite{yang25path} and NAPE combines heads without positional encoding and ALiBi heads under a sparse attention normalization \cite{vasylenko26}. GRAPE describes positional encodings as group actions on queries and keys and recovers RoPE, ALiBi and FoX as special cases \cite{zhang26grape}. Its additive family covers distance biases of the kind TWI uses, but the bias is not derived from a recurrent state. GAPE adds to RoPE a content-aware bias with gates on the query and the key, so that irrelevant distant tokens are suppressed while the bias still runs inside standard scaled dot-product attention \cite{ali26gape}. In TWI the horizon depends only on the query token and the penalty stays linear in distance, so it is embedded exactly in the dot product through the base-64 digits of the key position (Section~\ref{sec:embed}). Order also reaches the queries and keys through the phase of the resonator state and not through a rotary embedding. A recent proposal named Phase Attention studies token-aware phases in attention \cite{wang25tapa}. We therefore call our layer \emph{phase-coherent attention} to avoid confusion. Surveys of long-context evaluation warn that perplexity can hide failures of retrieval \cite{liu24lost,hsieh24}.

\subsection{Decay and gating inside attention}
Adaptive span learns how far back each head may look \cite{sukhbaatar19}. Expire-span predicts for each memory how long it should be kept \cite{sukhbaatar21}. The Forgetting Transformer (FoX) multiplies the attention weights by a cumulative product of data-dependent forget gates, which in log space is a learned, content-dependent distance bias \cite{lin25fox}. Selective attention lets earlier tokens mask later ones \cite{leviathan25}. TWI shares with FoX and GAPE the idea of an input-dependent horizon. In TWI, however, the horizon depends only on the query token and the penalty stays linear in distance, so it can be folded into the dot product. The queries and keys themselves carry order through the resonator phase.

\subsection{Linear recurrences and state space models}
HiPPO derived recurrent memories that project the past on orthogonal polynomials \cite{gu20hippo}. S4 made them trainable at scale \cite{gu22s4}. Diagonal variants showed that a complex diagonal state matrix is enough \cite{gupta22dss,gu22s4d}. S5 used a parallel scan over a multi-input state \cite{smith23s5}. Parallel scans for linear recurrences go back to prefix sums \cite{blelloch90,martin18}. The LRU reached similar results with a simple complex diagonal recurrence and careful normalization \cite{orvieto23}, close in spirit to our energy normalization. H3 \cite{fu23h3} and Hyena \cite{poli23} combined such layers with gating. Mamba made the step size input dependent \cite{gu24mamba} and Mamba-2 connected selective state spaces to linear attention \cite{dao24mamba2,katharopoulos20}. Mamba-3 makes the state complex valued, which amounts to a data-dependent rotation with decay \cite{lahoti26mamba3}. The TWI resonator is a recurrence of the same kind, but its phase is also read by an attention layer instead of being the only memory of the block. RetNet \cite{sun23retnet}, gated linear attention \cite{yang24gla}, Gated DeltaNet \cite{yang25gdn} and RWKV \cite{peng23rwkv} are further members of this family. Their known weakness is associative recall \cite{arora24}, which motivated hybrids such as Griffin \cite{de24griffin}, Jamba \cite{lieber24} and the MambaFormer study \cite{park24}. In TWI the recurrence does not replace attention. It feeds attention with phase-carrying features in every block.

\subsection{Oscillatory networks}
Coupled oscillator RNNs \cite{rusch21} and their linear successors \cite{rusch25} build second-order dynamics into recurrent networks. D-LinOSS learns the damping of such oscillators on several time scales \cite{boyer25}. These models stay purely recurrent, while in TWI the damping is chosen per token and the phase of the state is read by an attention layer whose horizon the query chooses. Liquid time-constant networks let the time constant depend on the input \cite{hasani21}. Traveling waves of activity have been proposed as a memory mechanism \cite{keller23}. Kuramoto-style oscillators have been used as neurons \cite{miyato25}. We borrow the classical description of a driven damped oscillator, with its quality factor and impulse response \cite{french71,oppenheim10}, but apply it to complex first-order recurrences whose output is read by attention.

\subsection{Concurrent work on forgetting and writing}
Work that appeared during this study also separates what attention should keep from what it should drop. One proposal adds a state space term and a forget term to the attention score \cite{shin26}. Recurrences that write a value with one gate and keep it otherwise go back to minimal gated units \cite{feng24} and have been used in recent positional-encoding-free models \cite{luo26,lim26}. The write-and-hold channels of Section~\ref{sec:latch} apply such a rule to a part of a rotating complex state that attention then reads.

\subsection{Efficient attention and fair comparison}
FlashAttention computes exact attention in tiles without storing the score matrix \cite{dao22,dao24}. FlexAttention compiles user-defined score modifications into such kernels \cite{dong24flex}. Our exact embedding avoids the need for that. Comparisons of architectures are sensitive to the budget, so equal compute and equal time are both used in the literature \cite{kaplan20,hoffmann22}, tuned baselines change conclusions \cite{melis18}, cost indicators can disagree with each other \cite{dehghani22} and run-to-run variance must be measured \cite{bouthillier21}. We follow these lessons and pre-register every experiment \cite{nosek18}.

\section{The TWI architecture}\label{sec:method}

\subsection{Block structure}
\begin{figure}[t]
\centering
\includegraphics[width=0.62\linewidth]{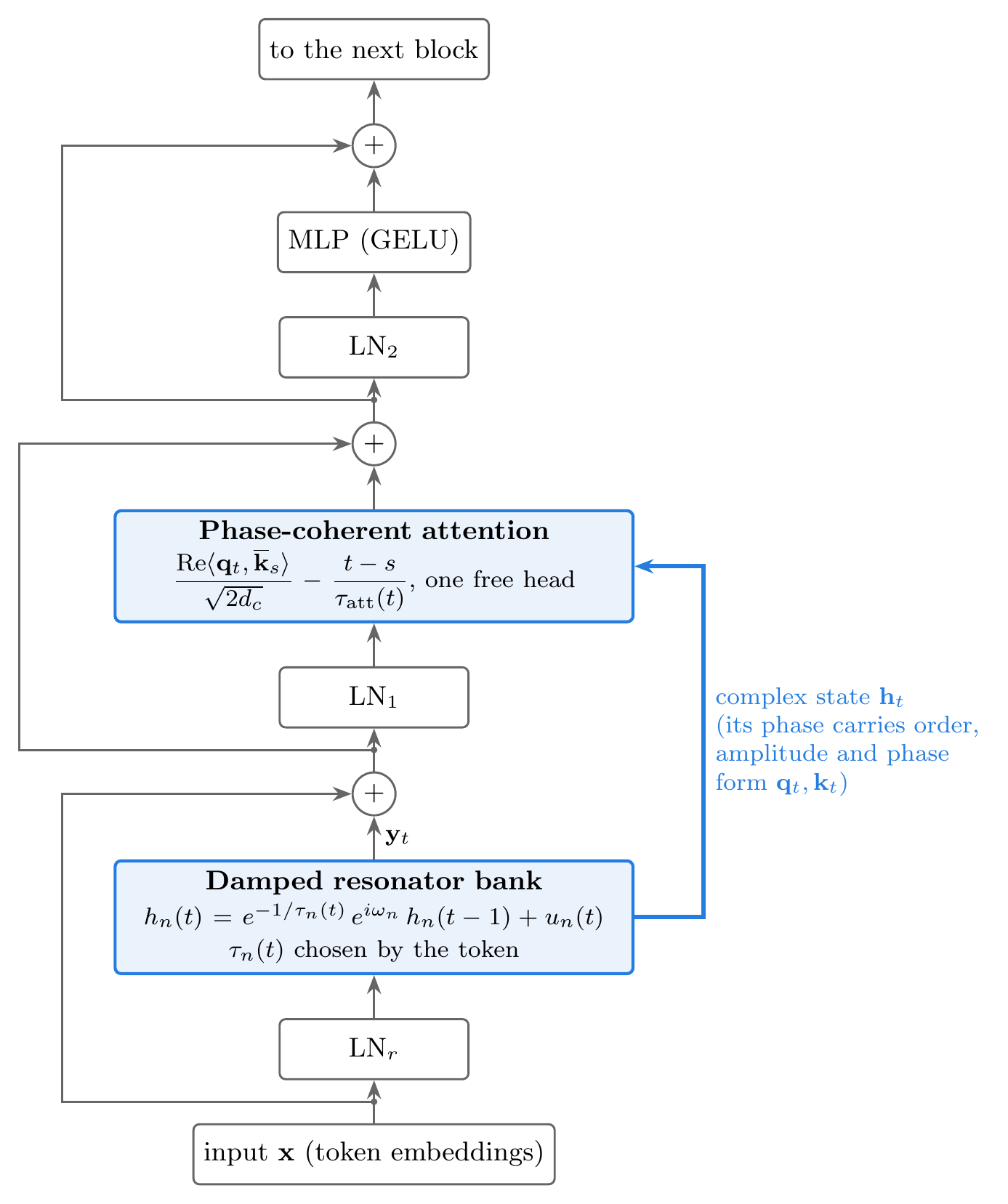}
\caption{One TWI block. The resonator bank produces a residual update $\mathbf{y}_t$ and a complex state $\mathbf{h}_t$. The attention layer forms its queries and keys from $\mathbf{h}_t$ and from the normalized hidden vector. Thin lines are residual connections.}
\label{fig:block}
\end{figure}

Let $\mathbf{x}_t\in\mathbb{R}^{d}$ be the hidden vector of token $t$. A TWI block applies three residual sub-layers with pre-normalization \cite{xiong20,ba16},
\begin{align}
(\mathbf{y}_t,\mathbf{h}_t) &= \mathrm{Res}\big(\mathrm{LN}_r(\mathbf{x})\big)_t, & \mathbf{x}_t &\leftarrow \mathbf{x}_t+\mathbf{y}_t,\label{eq:block1}\\
\mathbf{a}_t &= \mathrm{PCAtt}\big(\mathrm{LN}_1(\mathbf{x}),\mathbf{h}\big)_t, & \mathbf{x}_t &\leftarrow \mathbf{x}_t+\mathbf{a}_t,\label{eq:block2}\\
\mathbf{m}_t &= W_2\,\mathrm{GELU}\big(W_1\,\mathrm{LN}_2(\mathbf{x}_t)\big), & \mathbf{x}_t &\leftarrow \mathbf{x}_t+\mathbf{m}_t,\label{eq:block3}
\end{align}
where Res is the resonator bank, PCAtt is phase-coherent attention and the MLP uses GELU \cite{hendrycks16} without biases. Input and output embeddings are tied. Figure~\ref{fig:block} shows the block. No positional vector or rotation enters the network. The hidden vectors carry no position index. Order is carried by the phase of the resonator state and by the relative distance $t-s$ in the attention score of Section~\ref{sec:pca}, whose scale is chosen by the query token. In this sense TWI has no positional embedding, although like ALiBi it uses relative distance inside attention.

\subsection{Damped complex resonator bank}\label{sec:res}
Let $\mathbf{z}_t=\mathrm{LN}_r(\mathbf{x}_t)$ and let the bank have $N$ channels. Channel $n$ has a learned period $\lambda_n>2$, with angular frequency $\omega_n=2\pi/\lambda_n$ and a time constant that depends on the token,
\begin{equation}
\tau_n(t)=1+\exp\!\big(\min(b_n+\mathbf{w}_{\tau,n}^{\top}\mathbf{z}_t,\;12)\big).\label{eq:tau}
\end{equation}
The upper clamp keeps $\tau_n\le 1+e^{12}\approx1.63\times10^{5}$. The period is a per-channel parameter, $\lambda_n=2+\mathrm{softplus}(\ell_n)$. The complex input is
\begin{equation}
\psi_n(t)=(W_r\mathbf{z}_t)_n+i\,(W_i\mathbf{z}_t)_n,\qquad g_n(t)=\sigma\big((W_g\mathbf{z}_t)_n+c_n\big),\label{eq:psi}
\end{equation}
with $\sigma$ the logistic function. The state obeys the first-order complex recurrence
\begin{equation}
h_n(t)=\rho_n(t)\,e^{i\omega_n}\,h_n(t-1)+u_n(t),\qquad \rho_n(t)=e^{-1/\tau_n(t)},\label{eq:rec}
\end{equation}
driven by
\begin{equation}
u_n(t)=\sqrt{1-\rho_n(t)^2}\;g_n(t)\,\psi_n(t)-\mu_n,\label{eq:drive}
\end{equation}
where $\mu_n$ is the mean of $\sqrt{1-\rho_n^2}\,g_n\psi_n$ discussed in Section~\ref{sec:norm}. The output of the bank is
\begin{equation}
\mathbf{y}_t=\big(W_o[\Re\mathbf{h}_t;\Im\mathbf{h}_t]+\mathbf{b}_o\big)\odot\mathrm{SiLU}\big(W_{og}\mathbf{z}_t+\mathbf{b}_{og}\big),\label{eq:resout}
\end{equation}
with SiLU as in \cite{elfwing18}. The decay $\rho_n(t)$ is chosen by the current token, so a channel can keep a word for thousands of steps or drop it at once, in the same way as an input gate and a forget gate act in an LSTM \cite{hochreiter97,gers00}. Because \eqref{eq:rec} is linear in $h$, it is computed with a parallel scan \cite{blelloch90,martin18}.

\subsection{Impulse response and quality factor}\label{sec:impulse}
\begin{figure}[t]
\centering
\includegraphics[width=\linewidth]{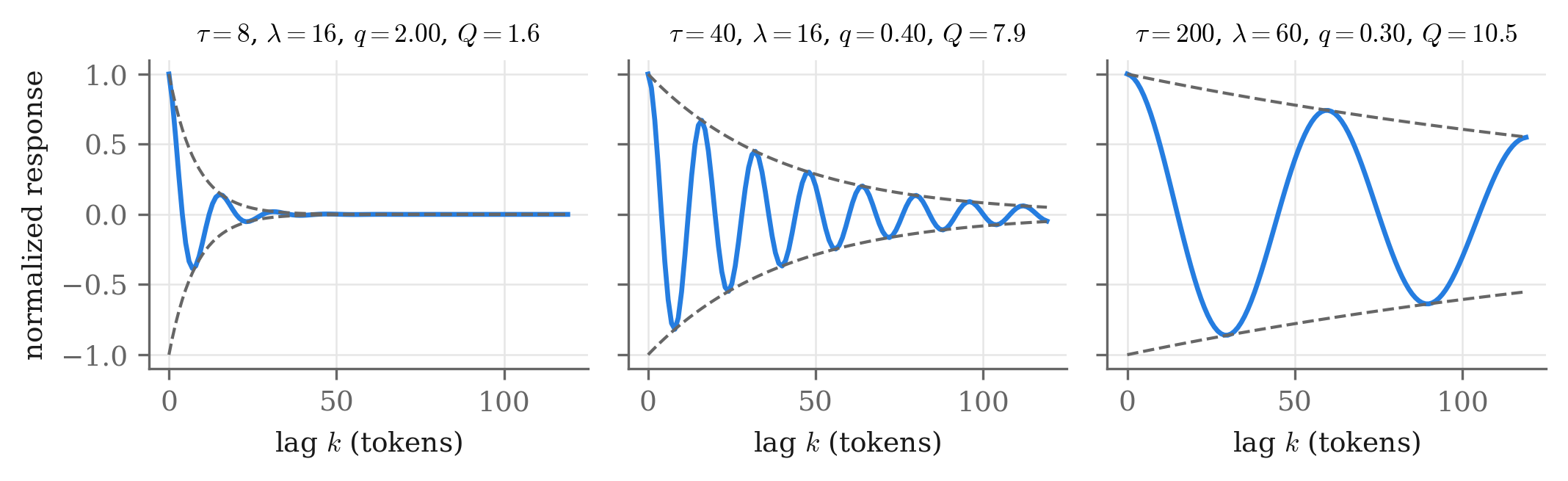}
\caption{Real part of the impulse response \eqref{eq:impulse} for three resonator channels, with the envelope $\pm e^{-k/\tau}$ dashed. Larger $Q$ means more oscillations before the trace fades.}
\label{fig:impulse}
\end{figure}

For a constant time constant $\tau$ the response of \eqref{eq:rec} to a unit impulse at lag $k\ge0$ is
\begin{equation}
h(t+k)=\big(e^{-1/\tau}e^{i\omega}\big)^{k}=e^{-k/\tau}\big(\cos\omega k+i\sin\omega k\big).\label{eq:impulse}
\end{equation}
The amplitude decays with time constant $\tau$ while the phase advances by $\omega$ per token, so the phase of the state tells how long ago an input arrived and the amplitude tells how much of it is left. The ratio of the two time scales is the quality factor of the oscillator \cite{french71}, $Q=\omega\tau/2$, which in our notation reads
\begin{equation}
Q_n=\frac{\pi\,\tau_n}{\lambda_n},\qquad q_n\equiv\frac{\lambda_n}{\tau_n}=\frac{\pi}{Q_n}.\label{eq:Q}
\end{equation}
A channel with $Q_n>1$ completes more than about one third of a cycle before its amplitude falls by $1/e$ and behaves as a resonator. A channel with $Q_n<1$ forgets before its phase turns much and behaves as a leaky integrator. Figure~\ref{fig:impulse} shows three examples.

\subsection{Energy normalization and AC coupling}\label{sec:norm}

Two properties of the recurrence decide whether it can be trained at scale, the scale of its state and its response to a constant input. For the first, suppose the drive in \eqref{eq:rec} were white with variance $s^2$ and $\tau$ were constant. The stationary variance of the state is then
\begin{equation}
\mathbb{E}|h|^2=\sum_{k=0}^{\infty}\rho^{2k}s^2=\frac{s^2}{1-\rho^{2}}.\label{eq:var}
\end{equation}
Without correction a channel with $\tau=2000$ would carry a state a thousand times stronger than one with $\tau=2$. The downstream layers would see wildly different scales. The factor $\sqrt{1-\rho^2}$ in \eqref{eq:drive} cancels the denominator of \eqref{eq:var}, so the stationary variance equals $s^2$ for every $\tau$. This is the same reasoning that led to the normalization of the LRU \cite{orvieto23}, applied here to a decay that changes from token to token. We refer to this correction as energy normalization.

Energy normalization does not protect against a nonzero mean. A constant component $\bar u$ in the drive produces the stationary state
\begin{equation}
\bar h=\frac{\bar u}{1-\rho\,e^{i\omega}},\qquad |\bar h|=\frac{|\bar u|}{\sqrt{1-2\rho\cos\omega+\rho^2}},\label{eq:dc}
\end{equation}
which is the frequency response of the channel evaluated at zero frequency \cite{oppenheim10}. For long periods and long memories both $1-\rho$ and $\omega$ are small, the denominator approaches $\sqrt{\tau^{-2}+\omega^2}$ and the gain grows towards $\min(\tau,\lambda/2\pi)$. Long, slow channels therefore amplify any bias in their input by a factor of up to several hundred while short channels do not. In a 13M model without correction we measured a condition number of about $10^{9}$ for the state covariance. We therefore remove the mean before the recurrence, as an electrical engineer removes the DC component of a signal with a coupling capacitor and call this step AC coupling. During training $\mu_n$ is the mean of $\sqrt{1-\rho_n^2}\,g_n\psi_n$ over the batch and sequence dimensions. At evaluation it is an exponential moving average of those batch means with momentum $0.01$. The training mean includes every position of the batch, so each token receives a contribution of weight $1/(BT)$ from every other token, including later ones. At 350M with $B=64$ and $T=512$ this weight is $1/32768$. Evaluation uses only the stored average, so all test perplexities are strictly causal. The leak cannot carry future information into a reported test perplexity, since that information is absent at evaluation. We have not proven that it leaves the course of optimization unchanged. A model that learned to rely on it would face a mismatch between training and evaluation, which is expected to work against TWI. A strictly causal running mean during training is a natural control for future work. Replacing the batch mean by the moving average during training as well made the 13M model about 20\% worse (test perplexity 46.87 against 39.08 on WikiText-103) and let the running mean drift to norms between 15 and 599, against 0.9 to 3.3 with the batch mean.

\subsection{Phase-coherent attention}\label{sec:pca}
The attention layer has $H$ heads of width $d_h$. Its keys and queries combine the resonator state with the hidden vector. The state is first normalized per token,
\begin{equation}
\tilde{\mathbf{h}}_t=\frac{\mathbf{h}_t}{\sqrt{\frac1N\sum_n|h_n(t)|^2+10^{-6}}},\label{eq:hnorm}
\end{equation}
and then mapped to $d_c$ complex dimensions per head by complex linear maps $A_q,A_k\in\mathbb{C}^{Hd_c\times N}$ without bias, to which a real projection of $\bar{\mathbf{x}}_t=\mathrm{LN}_1(\mathbf{x}_t)$ is added,
\begin{equation}
\mathbf{q}_t=A_q\tilde{\mathbf{h}}_t+\big(W_{qx}\bar{\mathbf{x}}_t+\mathbf{b}_q\big)_{\mathbb{C}},\qquad
\mathbf{k}_s=A_k\tilde{\mathbf{h}}_s+\big(W_{kx}\bar{\mathbf{x}}_s+\mathbf{b}_k\big)_{\mathbb{C}}.\label{eq:qk}
\end{equation}
The subscript $\mathbb{C}$ means that a real vector of length $2Hd_c$ is read as $Hd_c$ complex numbers. The score of head $j$ between query position $t$ and key position $s\le t$ is
\begin{equation}
e_j(t,s)=\frac{\Re\langle\mathbf{q}^{(j)}_t,\overline{\mathbf{k}}^{(j)}_s\rangle}{\sqrt{2d_c}}-\frac{t-s}{\tau^{(j)}_{\att}(t)},\qquad
\tau^{(j)}_{\att}(t)=1+\mathrm{softplus}\big(\beta_j+\mathbf{v}_j^{\top}\bar{\mathbf{x}}_t\big),\label{eq:score}
\end{equation}
where $\Re\langle\mathbf{q},\overline{\mathbf{k}}\rangle=\Re\mathbf{q}\cdot\Re\mathbf{k}+\Im\mathbf{q}\cdot\Im\mathbf{k}$. Values and the output projection are ordinary real linear maps with bias. The attention weights are $\mathrm{softmax}_s\,e_j(t,s)$ over $s\le t$.

\begin{figure}[t]
\centering
\includegraphics[width=\linewidth]{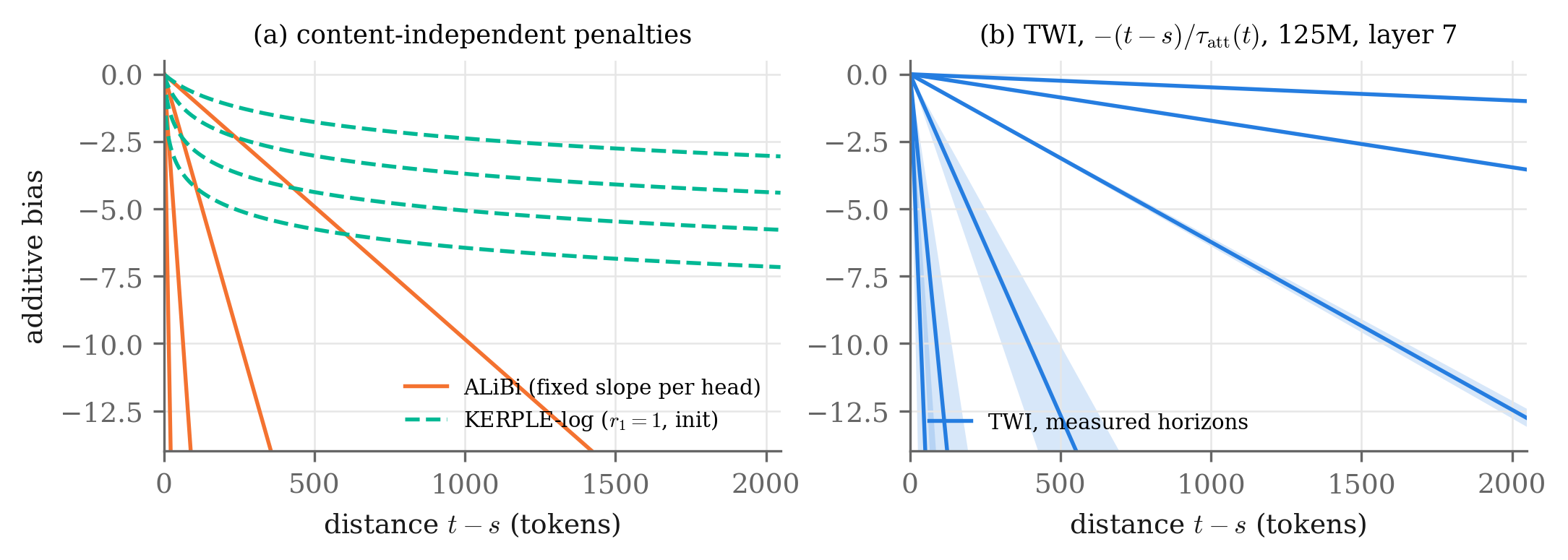}
\caption{Distance penalties. (a) ALiBi slopes and the initial KERPLE-log kernels for a 12-head model. (b) The term $-(t-s)/\tau_{\att}(t)$ in layer 7 of the trained 125M TWI model. Lines show the median horizon of each head over 8192 test tokens and the bands span the 10th to 90th percentiles.}
\label{fig:penalties}
\end{figure}

Two things carry order in \eqref{eq:score}. The first term compares complex states whose phases rotate at different speeds in different channels, so the score between two tokens depends on how far apart they are and on what came between them. The second term is a distance penalty whose horizon $\tau_{\att}$ is chosen by the query token, unlike ALiBi \cite{press22} where the slope is a constant of the head. Head $j=0$ has no distance term and can attend anywhere. Figure~\ref{fig:penalties} contrasts the fixed penalties of ALiBi and KERPLE with the horizons that a trained TWI model actually uses.

\subsection{Write-and-hold channels and length-aware sharpness}\label{sec:latch}
The bank of Section~\ref{sec:res} adds every gated input to its state. A value that must survive for a long time therefore collects all later inputs as noise. The extended model changes the last $N/8$ channels. They have no input gate and no mean removal and their drive is weighted by the amount that the state forgets,
\begin{equation}
h_n(t)=\rho_n(t)\,e^{i\omega_n}\,h_n(t-1)+\big(1-\rho_n(t)\big)\,\psi_n(t).\label{eq:latch}
\end{equation}
A token with a short memory time overwrites the channel and a token with a long one leaves it almost unchanged. The biases $b_n$ of these channels start at $\ln 512$, so they begin in the holding regime. The rule is that of a minimal gated unit \cite{feng24} applied to a complex state. It adds no parameters.

The second change multiplies the content queries of \eqref{eq:qk} by $p_j\ln(1+t)$, with one learned $p_j$ per head initialized at $1/\ln 512$. This is Scalable-Softmax \cite{nakanishi25} applied to the content part of the score only. The distance penalty is not scaled. The digits of \eqref{eq:embed} are therefore unchanged and the attention still runs on the standard causal kernel.

\subsection{Exact embedding of the horizon in the dot product}\label{sec:embed}
\begin{figure}[t]
\centering
\includegraphics[width=\linewidth]{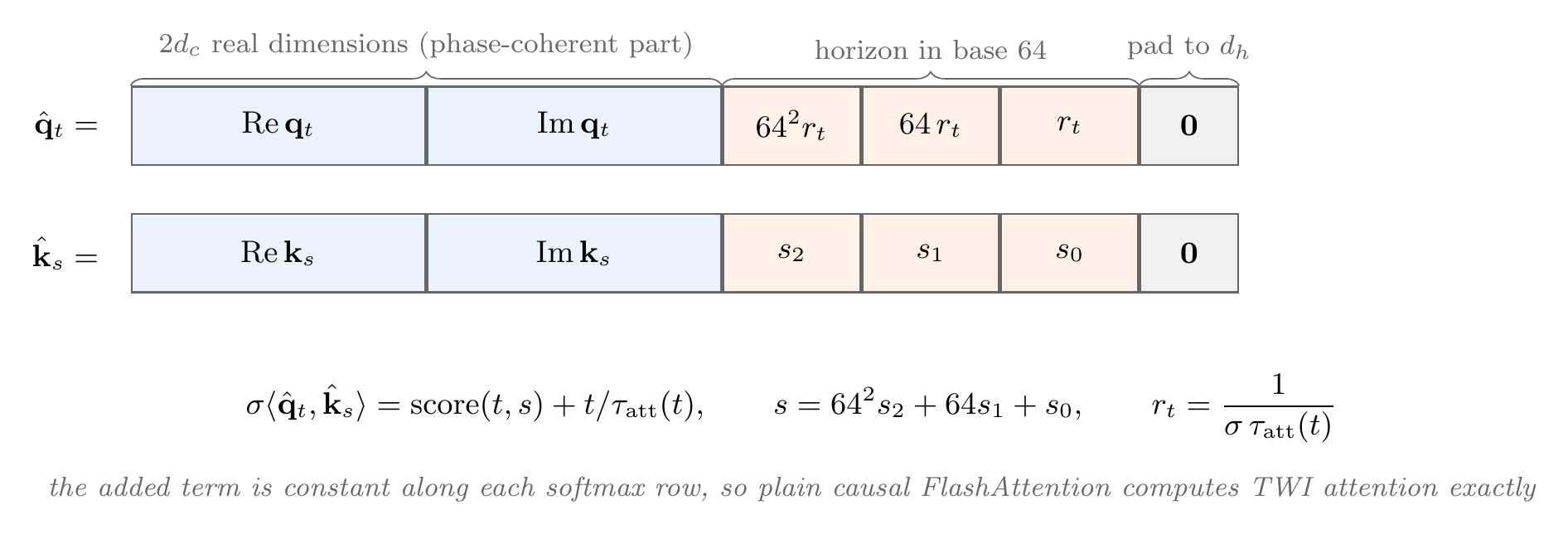}
\caption{Exact embedding of the input-dependent distance penalty. Three coordinates carry the key position in base 64 and the query horizon scaled by powers of 64. The rest of the head is padded with zeros.}
\label{fig:embed}
\end{figure}

An input-dependent bias normally prevents the use of fused attention kernels, which accept at most a causal mask. The linear form of \eqref{eq:score} avoids this. Write the key position in base 64,
\begin{equation}
s=64^2 s_2+64\,s_1+s_0,\qquad s_0,s_1,s_2\in\{0,\dots,63\},\label{eq:digits}
\end{equation}
let $\kappa=1/\sqrt{2d_c}$ be the scale of the dot product and $r_t=1/(\kappa\,\tau_{\att}(t))$. We extend the real query and key vectors by three coordinates (Figure~\ref{fig:embed}),
\begin{equation}
\hat{\mathbf{q}}_t=\big[\Re\mathbf{q}_t;\,\Im\mathbf{q}_t;\,64^2r_t;\,64\,r_t;\,r_t;\,\mathbf{0}\big],\qquad
\hat{\mathbf{k}}_s=\big[\Re\mathbf{k}_s;\,\Im\mathbf{k}_s;\,s_2;\,s_1;\,s_0;\,\mathbf{0}\big].\label{eq:embed}
\end{equation}
Then
\begin{equation}
\kappa\langle\hat{\mathbf{q}}_t,\hat{\mathbf{k}}_s\rangle=\kappa\,\Re\langle\mathbf{q}_t,\overline{\mathbf{k}}_s\rangle+\frac{s}{\tau_{\att}(t)}=e(t,s)+\frac{t}{\tau_{\att}(t)}.\label{eq:exact}
\end{equation}
The extra term $t/\tau_{\att}(t)$ does not depend on $s$, so it cancels in the softmax over each row. A standard causal attention call with scale $\kappa$ on $(\hat{\mathbf{q}},\hat{\mathbf{k}},\mathbf{v})$ returns exactly the TWI attention output. The padding makes the width equal to the head width $d_h$, which requires $2d_c+3\le d_h$.

\begin{proposition}
In bfloat16 \cite{kalamkar19} with fp32 accumulation and apart from the fp32 rounding of the accumulated logit, the only error of the embedding \eqref{eq:embed} is the rounding of $r_t$, which changes the effective horizon $\tau_{\att}(t)$ by a relative amount of at most $2^{-8}$, for every sequence length $T\le 64^3=262{,}144$.
\end{proposition}
\begin{proof}
The digits $s_0,s_1,s_2$ are integers not larger than 63 and are therefore exact in bfloat16, whose 8-bit significand represents every integer up to 256. Multiplication of $r_t$ by $64$ and $64^2$ changes only the exponent, so the three query coordinates are the same rounded number $\hat r_t$ times exact powers of two. The products and their sum are accumulated in fp32, where they are exact up to fp32 rounding. Hence the added term equals $\kappa\hat r_t s=s/\hat\tau_{\att}(t)$ with $|\hat\tau-\tau|/\tau\le2^{-8}$. Positions up to $64^3-1$ have three base-64 digits.
\end{proof}
The fp32 accumulation itself is not free of error. The logit carries the extra term $t/\tau_{\att}(t)$, which cancels in the softmax but enlarges the numbers being summed. Its fp32 rounding is of the order of $2^{-24}t/\tau_{\att}(t)$ in absolute value. Since $\tau_{\att}>1$, this is of the order of $2\times10^{-3}$ or less for every length up to 32{,}768 tokens, the longest we evaluate. It changes an attention weight by a relative amount of the same order. An implementation that subtracts the query position from the key digits would remove this term, at the cost of a per-row offset that standard kernels do not accept.
An earlier version of our code used a two-digit split with a top digit that could exceed 256 for $T>16{,}384$. It was replaced by the three-digit split before any evaluation beyond 8192 tokens was run. All results at 16{,}384 and 32{,}768 tokens in Section~\ref{sec:long} use the three-digit split.

\subsection{Implementation and cost}\label{sec:impl}
The bank has cost $O(TNd)$ per layer for its projections and $O(TN)$ for the scan. Attention keeps the $O(T^2d_h)$ cost of a Transformer. We use three implementations. The first (\texttt{fast}) computes the scan with chunked PyTorch \cite{paszke19} operations compiled with \texttt{torch.compile} \cite{ansel24}. The second (\texttt{fast2}) removes all tensor permutations between the scan and the projections. The third (\texttt{fast3}) fuses the normalization, the drive \eqref{eq:drive}, the scan and the output read-out into Triton \cite{tillet19} kernels with a hand-written backward pass. For the batch-mean coupling the gradient with respect to the pre-centering drive is the incoming gradient minus its batch mean, $\partial\mathcal{L}/\partial u'=G-\bar G$, which keeps the backward pass a single extra reduction. All three versions agree with a reference implementation to within bfloat16 rounding in 23 unit tests. The logarithm of the decay is clamped at $-60$ per scan chunk to avoid underflow.

\section{Experimental setup}\label{sec:setup}

\subsection{Data}
We used two corpora. WikiText-103 \cite{merity17} has 117.9M training tokens and 247k validation and 283k test tokens after GPT-2 byte-pair tokenization \cite{radford19,sennrich16}. For FineWeb-Edu \cite{penedo24} we used the \texttt{sample-10BT} release, with training shards 000 to 004 (3{,}752{,}956{,}914 tokens) and 10M validation and 10M test tokens taken from shard 013, which is never seen in training. All models train on sequences of $T=512$ tokens.

\subsection{Models and baselines}
All baselines share one code base with TWI, including the same embeddings, pre-LN blocks, GELU MLP, optimizer, data loader and evaluation. Attention projections in the baselines have no bias. Where TWI has extra parameters in the resonator, the baselines receive a wider MLP so that non-embedding parameter counts match within 0.3\% (Table~\ref{tab:configs}). The baselines are:
\begin{itemize}
\item ALiBi \cite{press22} with slopes $m_j=2^{-8(j+1)/H}$.
\item KERPLE-log \cite{chi22}, bias $-r_{1,j}\log(1+r_{2,j}(t-s))$ with positive $r_1,r_2$ through softplus, initialized at $r_1=1$ and $r_2$ equal to the ALiBi slopes.
\item FIRE \cite{li24fire}, bias $f_\theta\big(\psi(t-s)/\psi(\max(L,t))\big)$ with $\psi(x)=\log(cx+1)$ and an MLP $f_\theta$ of size $1\to32\to H$.
\item RoPE \cite{su24} with angles computed in fp32, evaluated as trained and with YaRN \cite{peng24yarn} applied at evaluation time.
\item FoX \cite{lin25fox}, with forget logits $\log\sigma(W_f\mathbf{x}_t)$ per head and cumulative sums in fp32.
\end{itemize}
A model without positional encoding \cite{haviv22,kazemnejad23} was trained once on WikiText-103 as a reference.

\begin{table}[t]
\centering
\caption{Model configurations. $d$ is the model width, $N$ the number of resonator channels per layer and $d_c$ the number of complex dimensions per head in the phase-coherent part. Parameter counts exclude embeddings.}
\label{tab:configs}
\small
\begin{tabular}{lcccccrrc}
\toprule
Scale & $d$ & Layers & Heads & $N$ & $d_c$ & TWI params & ALiBi params & GPU\\
\midrule
13M & 384 & 6 & 6 & 128 & 21 & 13{,}092{,}852 & 13{,}133{,}568 & RTX 3070\\
31M & 512 & 8 & 8 & 168 & 21 & 30{,}937{,}344 & 30{,}950{,}400 & RTX 3070\\
125M & 768 & 12 & 12 & 128 & 30 & 100{,}643{,}856 & 100{,}898{,}304 & RTX 3070\\
350M & 1024 & 24 & 16 & 128 & 30 & 349{,}479{,}296 & 349{,}276{,}160 & A100\\
\bottomrule
\end{tabular}
\end{table}

\begin{table}[t]
\centering
\caption{Experiment matrix. Each entry gives the number of seeds trained. Equal time (T) and equal steps (S) refer to the two comparison criteria. WT is WikiText-103, all other rows use FineWeb-Edu. RoPE rows are also evaluated with YaRN at 125M.}
\label{tab:matrix}
\small
\begin{tabular}{llcccccccc}
\toprule
Data & Scale & Crit. & TWI & ALiBi & KERPLE & FIRE & RoPE & FoX & No PE\\
\midrule
WT & 13M & T & 2 & 2 & -- & -- & 2 & -- & 1\\
FW & 13M & T & 1 & 1 & 1 & 1 & -- & 1 & --\\
FW & 31M & T & 1 & 1 & -- & -- & -- & -- & --\\
FW & 125M & T & 2 & 2 & 2 & 1 & 1 & 1 & --\\
FW & 350M & T & 2 & 2 & 1 & -- & -- & -- & --\\
\midrule
FW & 13M & S & 1 & 1 & -- & -- & -- & -- & --\\
FW & 31M & S & 1$^{a}$ & 1$^{a}$ & -- & -- & -- & -- & --\\
FW & 125M & S & 2 & 2 & -- & -- & 1 & -- & --\\
\bottomrule
\multicolumn{10}{l}{\footnotesize $^{a}$Plus three further learning rates each (Figure~\ref{fig:lr}). Ablations are listed in Table~\ref{tab:abl}.}
\end{tabular}
\end{table}

\subsection{Training}
All models use AdamW \cite{kingma15,loshchilov19} with $\beta=(0.9,0.95)$, weight decay $0.1$ on matrices only, gradient clipping at 1.0 and bfloat16 autocast \cite{micikevicius18,kalamkar19}. The learning rate warms up linearly for 500 steps to $\eta_{\max}=10^{-3}$ and then follows a cosine \cite{loshchilov17} to $\eta_{\min}=0.01\,\eta_{\max}$,
\begin{equation}
\eta(p)=\eta_{\min}+\tfrac12(\eta_{\max}-\eta_{\min})\big(1+\cos\pi p\big),\label{eq:lr}
\end{equation}
where $p\in[0,1]$ is the fraction of the budget used. Under the equal-time criterion $p$ is the fraction of the wall-clock budget, so every model finishes its schedule when the clock runs out regardless of how many steps it managed. The batch is 16 sequences at 13M to 125M and 64 sequences at 350M. Resonator periods $\lambda_n$ are initialized log-uniformly in $[3,2048]$ in random order, the biases $b_n$ so that the initial $\tau_n$ is log-uniform in $[4,2048]$ with $\mathbf{w}_\tau=\mathbf{0}$. The attention offsets $\beta_j$ so that the initial horizons are log-uniform in $[2,2048]$ across heads with $\mathbf{v}_j=\mathbf{0}$. The complex maps $A_q,A_k$ start with standard deviation $1/\sqrt{2N}$.

\subsection{Evaluation and comparison criteria}
\begin{figure}[t]
\centering
\includegraphics[width=\linewidth]{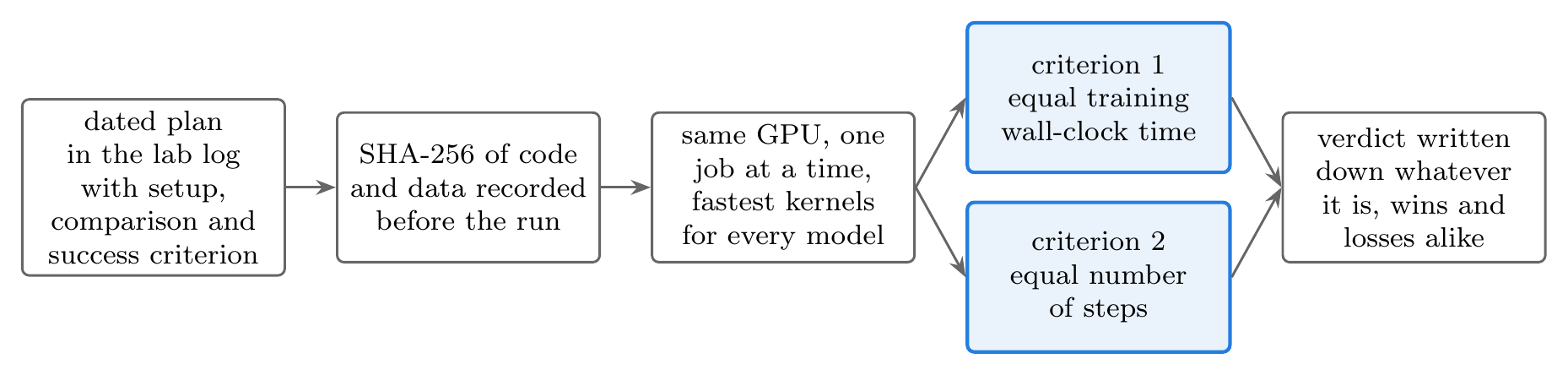}
\caption{Protocol followed for every experiment.}
\label{fig:protocol}
\end{figure}

Test perplexity is computed on non-overlapping windows of length $L$ from 512 to 8192 tokens, on the whole WikiText-103 test set and on 2M tokens of the FineWeb-Edu test split. We also report the perplexity of the last 512 tokens of each window, which isolates whether a model uses context beyond its training length. The relative advantage of TWI over a baseline B is
\begin{equation}
\Delta_{\mathrm{B}}(L)=100\cdot\frac{\mathrm{PPL}_{\mathrm{B}}(L)-\mathrm{PPL}_{\mathrm{TWI}}(L)}{\mathrm{PPL}_{\mathrm{B}}(L)}\;\%,\label{eq:delta}
\end{equation}
so positive values favor TWI. Every comparison uses one of two criteria (Figure~\ref{fig:protocol}). Under \emph{equal time} all models train for the same wall-clock budget on the same GPU, one job at a time, each with the fastest kernels available in our code base (Section~\ref{sec:cost}). The budgets were 2000~s at 13M, 2400~s at 31M, 12{,}600~s at 125M and 26{,}100~s at 350M. Under \emph{equal steps} all models take the same number of optimizer steps, namely 13{,}500 at 13M, 11{,}000 at 31M and 30{,}000 at 125M. The first criterion charges TWI for its extra cost per step. The second measures what the architecture learns from the same data. The training budget is also expressed as tokens per non-embedding parameter, $D/N_{\mathrm{p}}$ \cite{kaplan20,hoffmann22}.

Three further evaluations go beyond perplexity at 8192 tokens. For contexts of 16{,}384 and 32{,}768 tokens, which are 32 and 64 times the training length, we use 1M tokens of the same FineWeb-Edu test split in non-overlapping windows, without any interpolation or rescaling. The downstream tasks are LAMBADA \cite{paperno16}, HellaSwag \cite{zellers19}, PIQA \cite{bisk20} and ARC-Easy \cite{clark18}, each on its full evaluation set (5153, 10{,}042, 1838 and 2376 items) and zero-shot. For the multiple-choice tasks the predicted answer is the continuation with the highest summed log-probability. For LAMBADA a prediction is correct when every token of the last word is decoded greedily and we also report the perplexity of the last word. We implemented these tasks ourselves following the conventions of common evaluation harnesses, so absolute numbers are comparable between our models but not exactly with published scores. With about 1.3B training tokens at 350M our models are also far less trained than published models of the same size. The summary score is the mean accuracy of the four tasks. The passkey test follows the prompt format of \cite{mohtashami23}. It hides a random five-digit number in a long stretch of repeated filler sentences and asks for it at the end of the context. For each length from 1024 to 16{,}384 tokens (32{,}768 at 125M and from 512 to 65{,}536 tokens at one billion parameters) we place the key at 20 depths spread evenly between 2.5\% and 97.5\% of the context. We report the accuracy of greedy decoding and the mean log-probability per token of the correct key. The second measure is continuous and remains informative when no model recovers the key exactly. Ablations, downstream tasks and the passkey test were run on the RTX 3070, the 350M models from the checkpoints trained on the A100.

\subsection{Pre-registration}
The procedure of this section covers the experiments of the first version of this work, which are all those of Section~\ref{sec:results} except the last two subsections. The extensions and the models of one billion parameters were not entered in this log. Before each run we wrote the configuration, the comparison and the success criterion into a laboratory log and recorded SHA-256 hashes of the code and data files. A script verified the hashes at launch. Results were added to the same log in the order they arrived, including runs in which TWI lost. The log is an internal laboratory record and not an entry in an external registry. Each pre-registration lists the hashes of the code it refers to, so a reader can check that the released code is the code that produced each result. The ablations of Section~\ref{sec:abl} were registered together with their success rule before the first of them started. An ablation counts as evidence for a component if removing it makes test perplexity worse by more than 1\% at both 512 and 8192 tokens. For the phase and the attention the same must hold with a second seed and at 31M. The downstream comparison was registered with the rule that the mean accuracy of TWI must not fall more than one percentage point below that of ALiBi. Two seeds were run for the main comparisons at 13M, 125M and 350M, as recommended for measuring run-to-run variation \cite{bouthillier21}.

\subsection{Hardware and software}
All experiments at 13M, 31M and 125M were run on a workstation with an AMD Ryzen 7 5800X processor (Advanced Micro Devices, Santa Clara, CA, USA) with 8 cores and 16 threads, 62~GB of RAM and an NVIDIA GeForce RTX 3070 graphics card (NVIDIA Corporation, Santa Clara, CA, USA) with 8~GB of GDDR6 memory and driver 570.211.01. The software stack was Python 3.10.12, PyTorch 2.6.0 built for CUDA 12.4 \cite{paszke19,ansel24} and Triton 3.2.0 \cite{tillet19}. The 350M experiments were run on a server with one NVIDIA A100-SXM4 accelerator (NVIDIA Corporation, Santa Clara, CA, USA) with 80~GB of HBM2e memory and an AMD EPYC 7532 processor (Advanced Micro Devices, Santa Clara, CA, USA) with 32 cores, using driver 595.91.07, Python 3.12.3, PyTorch 2.6.0 built for CUDA 12.4 and Triton 3.2.0. The same 23 unit tests passed on both machines.

\section{Results}\label{sec:results}

\subsection{WikiText-103 at 13M}
Table~\ref{tab:wt103} lists the first comparison, made at equal time on WikiText-103. TWI is better than ALiBi at every length with both seeds, by 3.9\% at 512 tokens and 1.5\% at 8192 tokens on the mean of the seeds, although it completed about 8\% fewer steps. RoPE is close to TWI inside the training length and fails outside it. The model without positional encoding, trained in an earlier and shorter run, reaches 54.5 at 512 tokens and then collapses (103.5 at 1024 and above 2000 at 2048).

\begin{table}[t]
\centering
\caption{WikiText-103 test perplexity of 13M models trained for 2000~s on the RTX 3070. Training length 512.}
\label{tab:wt103}
\small
\begin{tabular}{llrrrrrr}
\toprule
Model & Seed & $L=512$ & 1024 & 2048 & 4096 & 8192 & Steps\\
\midrule
\multirow{2}{*}{TWI} & 1 & \textbf{39.08} & \textbf{37.33} & \textbf{36.58} & \textbf{36.41} & 36.36 & 13{,}674\\
 & 2 & 39.25 & 37.48 & 36.79 & 36.51 & \textbf{36.29} & 13{,}679\\
\multirow{2}{*}{ALiBi} & 1 & 40.74 & 38.74 & 37.67 & 37.13 & 36.74 & 14{,}888\\
 & 2 & 40.80 & 38.90 & 37.93 & 37.42 & 37.04 & 14{,}898\\
\multirow{2}{*}{RoPE} & 1 & 39.87 & 60.55 & 143.37 & 317.86 & 668.77 & 14{,}622\\
 & 2 & 39.70 & 76.39 & 171.96 & 357.90 & 729.83 & --\\
\bottomrule
\end{tabular}
\end{table}

\subsection{FineWeb-Edu at equal time}
Table~\ref{tab:fineweb} collects the equal-time results on FineWeb-Edu. At 13M TWI leads all baselines up to 4096 tokens. At 8192 tokens FoX is 0.9\% better than TWI and KERPLE is level with it. On the last 512 tokens of the 8192 windows ALiBi, KERPLE and FoX all beat TWI. At this size the advantage of TWI is therefore largest at short and medium lengths. At 31M TWI leads ALiBi at every length, by 2.4\% at 512 and 0.7\% at 8192.

\begin{figure}[t]
\centering
\includegraphics[width=\linewidth]{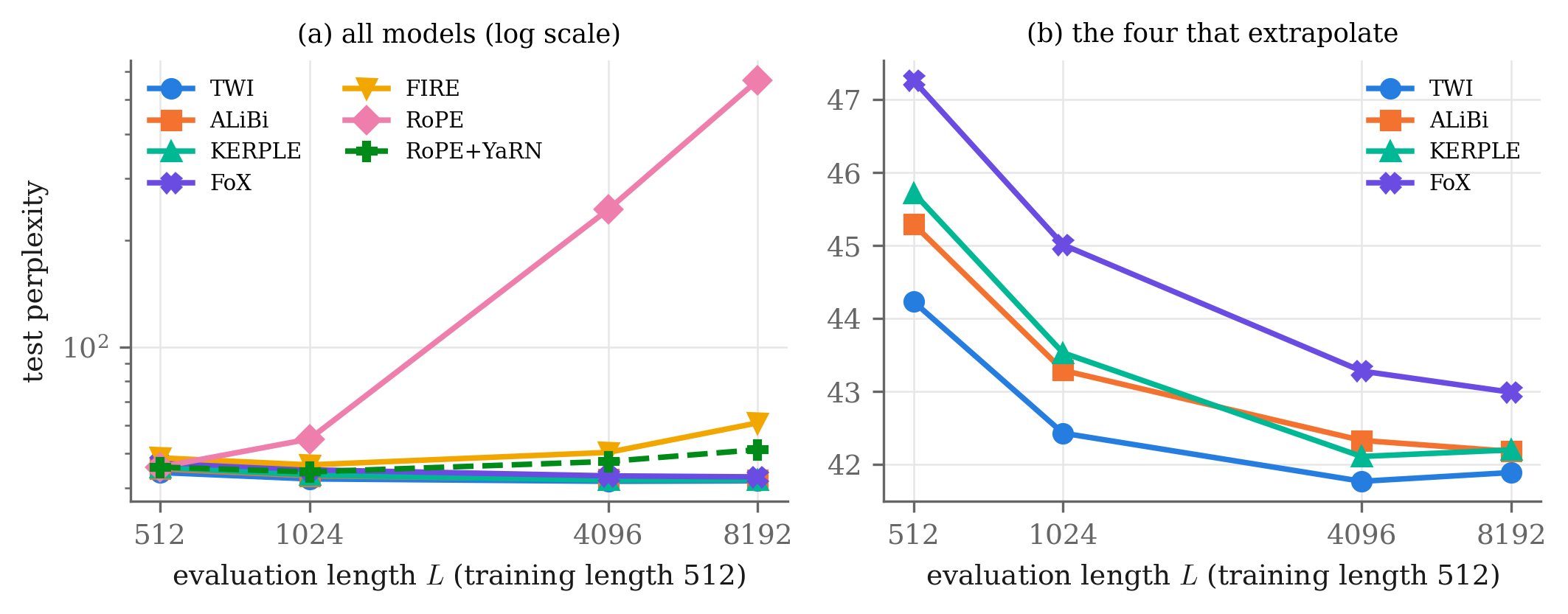}
\caption{FineWeb-Edu test perplexity of 125M models trained for 12{,}600~s, as a function of evaluation length. (a) All models on a logarithmic scale. (b) The four models that extrapolate. TWI, ALiBi and KERPLE are means of two seeds.}
\label{fig:125m}
\end{figure}

At 125M (Figure~\ref{fig:125m}) TWI has the lowest perplexity at every length, with both seeds and against every baseline. Averaged over two seeds the advantage over ALiBi is 2.3\%, 2.0\%, 1.3\% and 0.7\% at 512, 1024, 4096 and 8192 tokens. Over KERPLE the figures are 3.3\%, 2.5\%, 0.8\% and 0.7\%. All four pairings of TWI and ALiBi seeds favor TWI, as do all four pairings with KERPLE. The spread between seeds is at most 0.25\% for TWI and 0.4\% for ALiBi. FoX trails TWI by 6.5\% at 512 tokens and 2.6\% at 8192 tokens. It improves steadily with length, so its handicap at 125M comes mostly from the short contexts. FIRE extrapolates to 1024 tokens and then degrades. RoPE fails beyond the training length. YaRN repairs most of the damage but remains far behind the extrapolating models.

\begin{table}[t]
\centering
\caption{FineWeb-Edu test perplexity at equal training time on the RTX 3070. At 125M the rows give the mean of two seeds where available. The last column is the perplexity of the last 512 tokens of each 8192-token window ($^{\ast}$seed 1 only).}
\label{tab:fineweb}
\small
\begin{tabular}{llrrrrrr}
\toprule
Scale & Model & $L=512$ & 1024 & 2048 & 4096 & 8192 & Last 512\\
\midrule
\multirow{5}{*}{13M} & TWI & \textbf{67.23} & \textbf{64.65} & \textbf{64.09} & \textbf{64.28} & 64.87 & 63.55\\
 & ALiBi & 70.33 & 67.40 & 66.03 & 65.32 & 64.98 & 62.83\\
 & KERPLE & 70.71 & 67.56 & 65.92 & 65.12 & 64.90 & 62.63\\
 & FIRE & 73.65 & 70.76 & 71.57 & 77.24 & 88.93 & 109.6\\
 & FoX & 70.47 & 67.36 & 65.64 & 64.71 & \textbf{64.26} & \textbf{61.84}\\
\midrule
\multirow{2}{*}{31M} & TWI & \textbf{63.51} & \textbf{60.91} & \textbf{59.90} & \textbf{59.63} & \textbf{59.87} & --\\
 & ALiBi & 65.07 & 62.34 & 61.18 & 60.58 & 60.31 & --\\
\midrule
\multirow{7}{*}{125M} & TWI (2 seeds) & \textbf{44.23} & \textbf{42.43} & -- & \textbf{41.77} & \textbf{41.89} & \textbf{40.95}$^{\ast}$\\
 & ALiBi (2 seeds) & 45.29 & 43.29 & -- & 42.33 & 42.18 & --\\
 & KERPLE (2 seeds) & 45.72 & 43.53 & -- & 42.11 & 42.20 & --\\
 & FoX & 47.26 & 45.01 & -- & 43.28 & 42.99 & 41.34\\
 & FIRE & 48.66 & 46.48 & -- & 50.41 & 61.06 & 84.2\\
 & RoPE & 45.84 & 54.99 & -- & 244.45 & 566.38 & --\\
 & RoPE + YaRN & 45.84 & 44.40 & -- & 47.52 & 51.31 & --\\
\bottomrule
\end{tabular}
\end{table}

\subsection{Equal number of steps}
\begin{figure}[t]
\centering
\includegraphics[width=\linewidth]{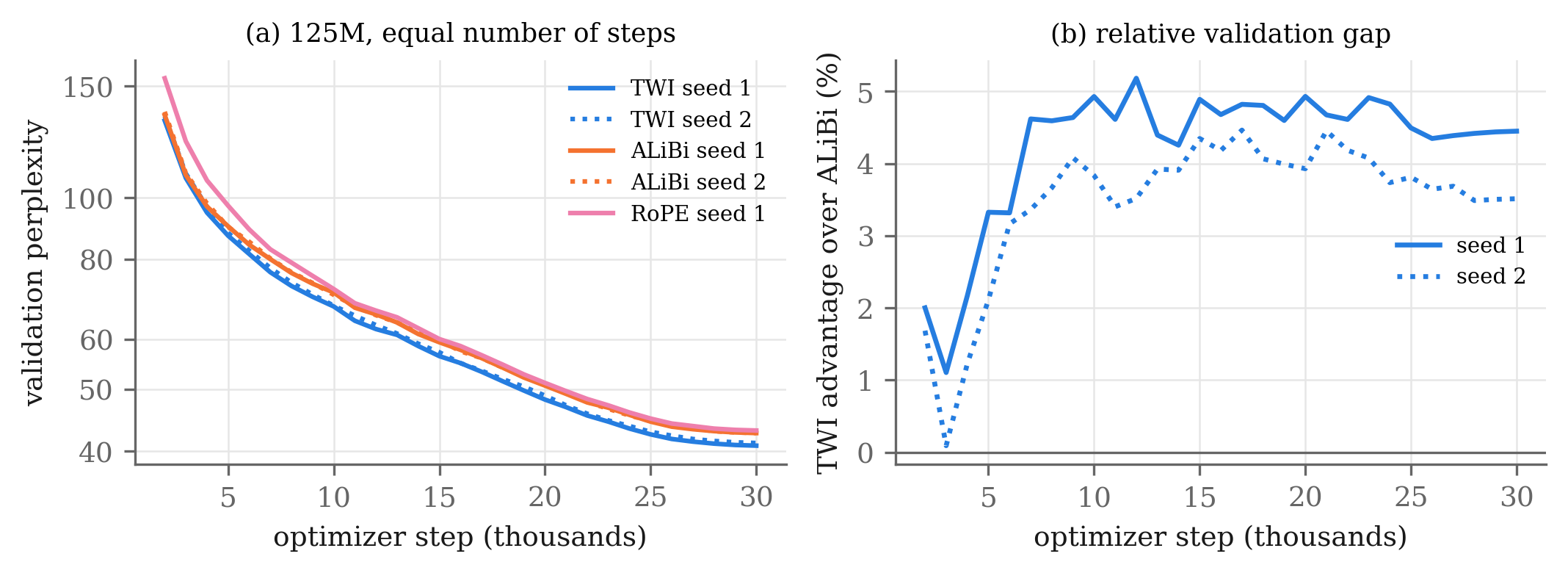}
\caption{125M models trained for 30{,}000 steps. (a) Validation perplexity. (b) Relative validation advantage of TWI over ALiBi for each seed.}
\label{fig:steps}
\end{figure}

\begin{figure}[t]
\centering
\includegraphics[width=0.62\linewidth]{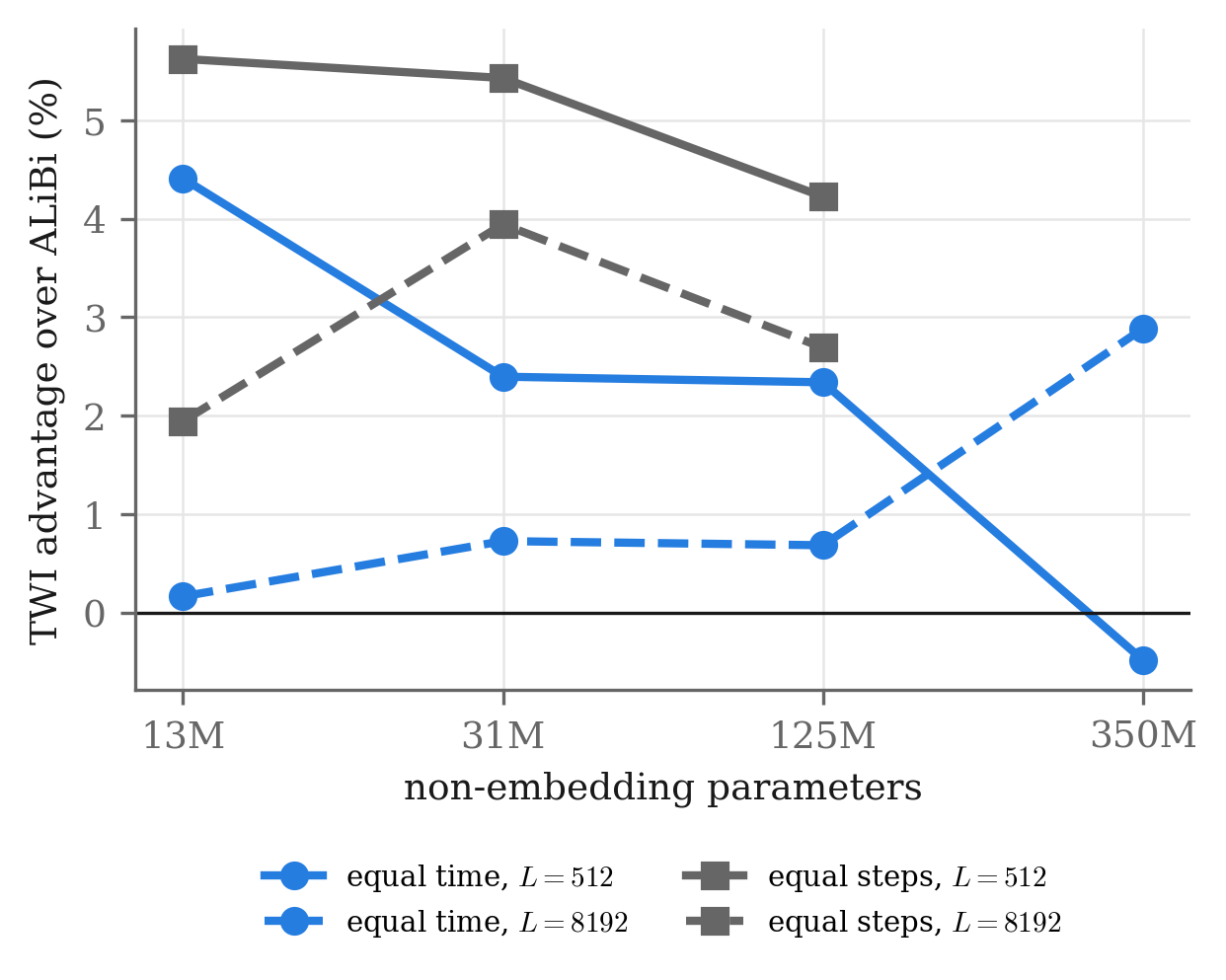}
\caption{Advantage of TWI over ALiBi, Eq.~\eqref{eq:delta}, at 512 and 8192 tokens under both criteria.}
\label{fig:scale}
\end{figure}

With the same number of steps the gap widens (Table~\ref{tab:steps}). At 125M TWI is ahead of ALiBi by 4.2\%, 3.9\%, 3.3\% and 2.7\% at 512, 1024, 4096 and 8192 tokens on the mean of two seeds. It is ahead by at least 3.7\%, 3.4\%, 2.7\% and 2.2\% in the least favorable pairing of seeds. The validation curves of Figure~\ref{fig:steps} separate early and stay apart. At 10k, 20k and 30k steps the validation perplexity is 67.5, 48.2 and 40.8 for TWI, 71.0, 50.7 and 42.7 for ALiBi and 71.9, 51.2 and 43.1 for RoPE. Figure~\ref{fig:scale} puts both criteria side by side for the three sizes trained on the RTX 3070. Under equal steps the advantage at 512 tokens is between 4.2\% and 5.6\% at every size.

\begin{table}[t]
\centering
\caption{FineWeb-Edu test perplexity at an equal number of optimizer steps.}
\label{tab:steps}
\small
\begin{tabular}{lllrrrr}
\toprule
Scale & Steps & Model & $L=512$ & 1024 & 4096 & 8192\\
\midrule
\multirow{2}{*}{13M} & \multirow{2}{*}{13{,}500} & TWI & \textbf{67.50} & \textbf{64.85} & \textbf{64.44} & \textbf{64.98}\\
 & & ALiBi & 71.52 & 68.55 & 66.58 & 66.27\\
\midrule
\multirow{2}{*}{31M} & \multirow{2}{*}{11{,}000} & TWI & \textbf{64.13} & \textbf{61.49} & \textbf{60.21} & \textbf{60.41}\\
 & & ALiBi & 67.81 & 64.97 & 63.17 & 62.89\\
\midrule
\multirow{6}{*}{125M} & \multirow{6}{*}{30{,}000} & TWI seed 1 & \textbf{44.35} & \textbf{42.50} & \textbf{41.78} & \textbf{41.93}\\
 & & TWI seed 2 & 44.77 & 42.96 & 42.24 & 42.31\\
 & & ALiBi seed 1 & 46.48 & 44.47 & 43.46 & 43.31\\
 & & ALiBi seed 2 & 46.57 & 44.46 & 43.41 & 43.26\\
 & & RoPE & 46.87 & 57.74 & 236.45 & 449.79\\
 & & RoPE + YaRN & 46.87 & 45.39 & 48.37 & 51.76\\
\bottomrule
\end{tabular}
\end{table}

\subsection{Training budget and the crossover}
\begin{figure}[t]
\centering
\includegraphics[width=0.62\linewidth]{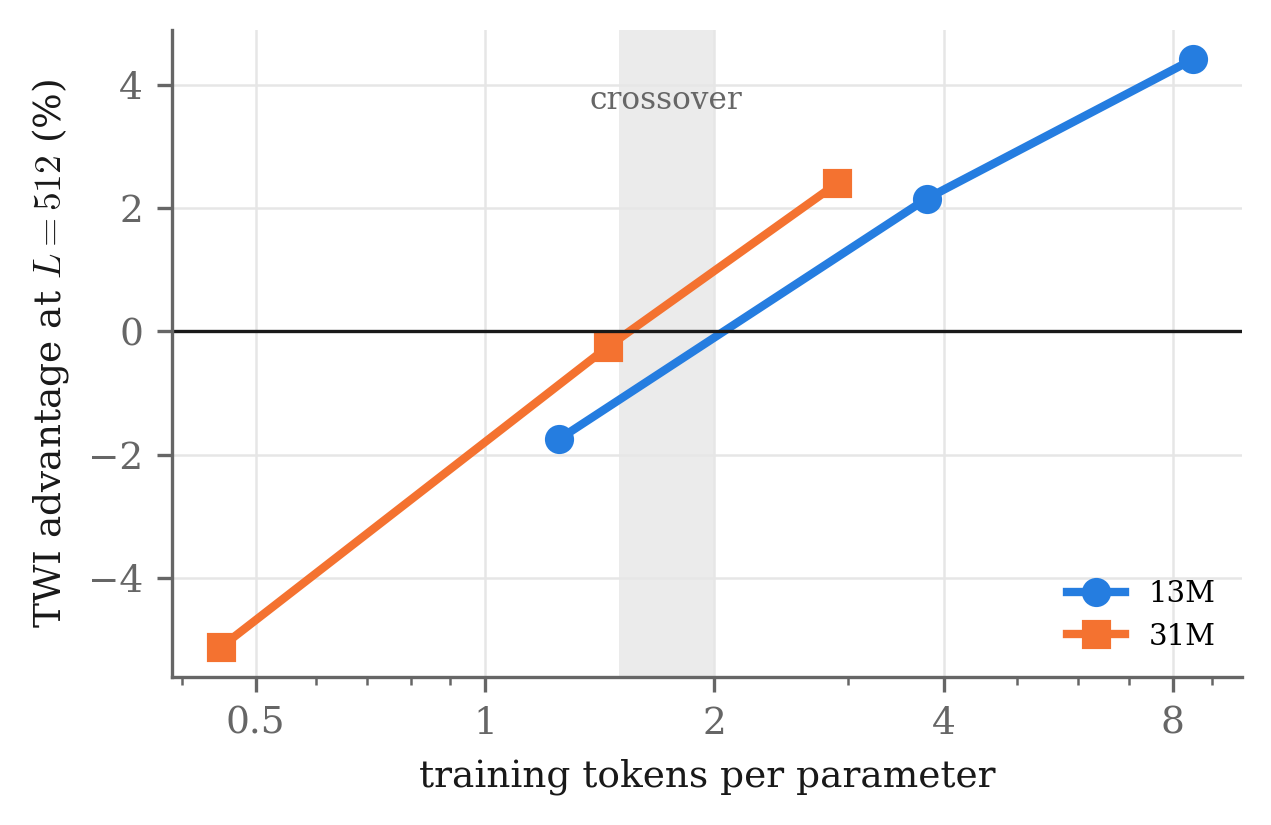}
\caption{Advantage of TWI over ALiBi at 512 tokens as a function of training tokens per non-embedding parameter (equal time, FineWeb-Edu).}
\label{fig:crossover}
\end{figure}

TWI does not win from the first step. Figure~\ref{fig:crossover} plots its advantage at 512 tokens against the number of training tokens per parameter. At 13M it is $-1.75\%$ after 300~s (1.25 tokens per parameter), $+2.15\%$ after 900~s (3.8) and $+4.41\%$ after 2000~s (8.5). At 31M it is $-5.12\%$ at 0.45 tokens per parameter, $-0.25\%$ at 1.45 and $+2.40\%$ at 2.9. The 31M curve crosses zero near 1.6 tokens per parameter. The 13M curve crosses it between its measurements at 1.25 and 3.8 tokens per parameter, near 2.1 by interpolation in the logarithm of the budget. This explains an early negative result that we recorded at 125M on the RTX 3070. With budgets of 0.4 to 0.6 tokens per parameter, ALiBi won by 4.5\% to 7\% in all eight TWI variants we tried. The 125M runs in Table~\ref{tab:fineweb} train for about 2.4 tokens per parameter and the 350M runs for about 3.6.

\subsection{Learning-rate sweep}
\begin{figure}[t]
\centering
\includegraphics[width=\linewidth]{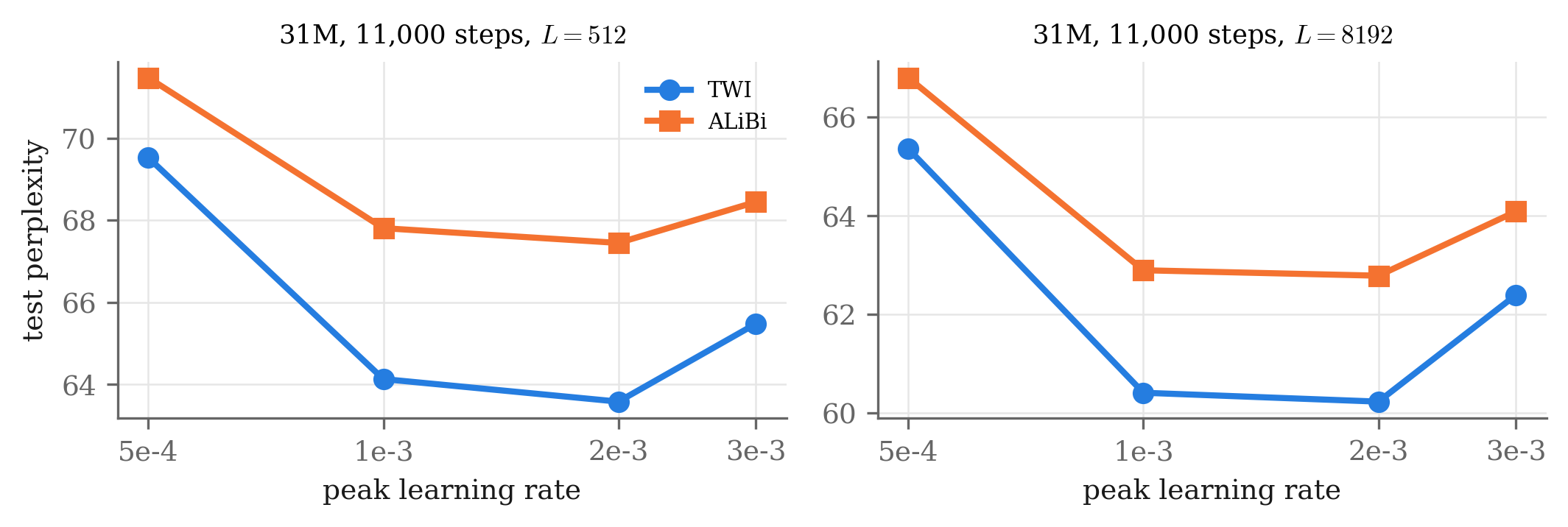}
\caption{Learning-rate sweep at 31M with 11{,}000 steps. Test perplexity at 512 and 8192 tokens.}
\label{fig:lr}
\end{figure}

To check that the default learning rate does not favor TWI, we trained both models at 31M for 11{,}000 steps with four peak rates (Figure~\ref{fig:lr}). Both reach their best result at $2\times10^{-3}$ and TWI is better at every rate. Comparing each model at its own best rate, TWI leads by 5.7\%, 5.5\%, 4.7\% and 4.1\% at 512, 1024, 4096 and 8192 tokens (63.58 against 67.45 at 512 tokens and 60.23 against 62.78 at 8192 tokens).

\subsection{350M on the A100}
\begin{figure}[t]
\centering
\includegraphics[width=\linewidth]{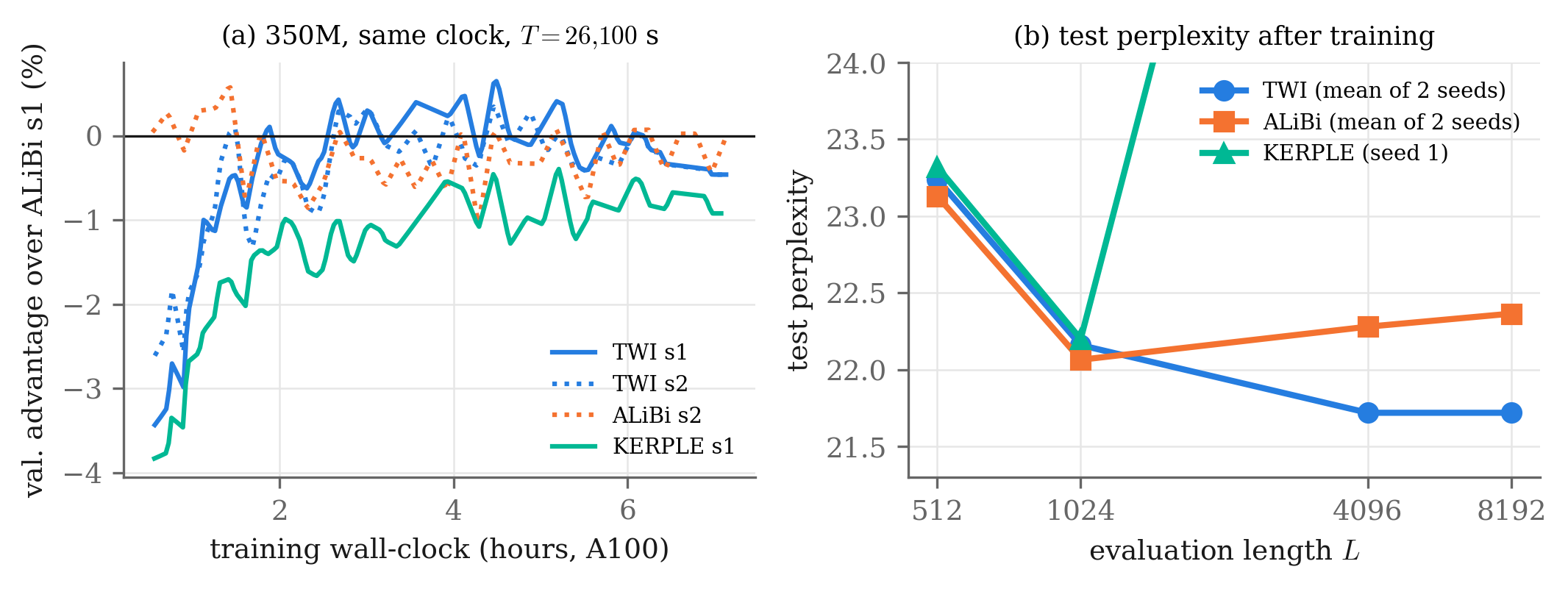}
\caption{350M models on the A100. (a) Relative validation advantage over ALiBi seed 1 at the same wall-clock time. (b) Test perplexity after training. KERPLE leaves the plotted range beyond 1024 tokens (Table~\ref{tab:350m}).}
\label{fig:350m}
\end{figure}

At 350M all models trained for 26{,}100~s on the A100 with the fused \texttt{fast3} kernels for TWI. Table~\ref{tab:350m} and Figure~\ref{fig:350m} give the results. TWI completed 38{,}609 and 38{,}594 steps and ALiBi 40{,}558 and 40{,}619. Averaged over two seeds, ALiBi is 0.5\% better at 512 tokens and 0.4\% better at 1024 tokens. Beyond the training length the order reverses and TWI is ahead by 2.5\% at 4096 tokens and 2.9\% at 8192 tokens. On the last 512 tokens of each window the gap is 3.9\% at 4096 and 3.3\% at 8192 tokens. At these two lengths TWI is better than both ALiBi seeds. The two TWI seeds differ by at most 0.2\%. The two ALiBi seeds agree inside the training length but differ by 4.9\% at 8192 tokens, so at this size the extrapolation of ALiBi depends on the seed while that of TWI does not. KERPLE matched the other two models up to 1024 tokens but did not extrapolate at this size. We have not yet isolated the cause, since the same code extrapolated at 13M and 125M.

\begin{table}[t]
\centering
\caption{FineWeb-Edu test perplexity of 350M models trained for 26{,}100~s on the A100. Values in parentheses are perplexities of the last 512 tokens of each window.}
\label{tab:350m}
\small
\begin{tabular}{llllll}
\toprule
Model & $L=512$ & 1024 & 4096 & 8192 & Steps\\
\midrule
TWI seed 1 & 23.26 & 22.18 (21.11) & 21.73 (21.39) & \textbf{21.71} (20.97) & $>$38{,}000\\
TWI seed 2 & 23.22 & 22.14 (21.08) & \textbf{21.71} (21.39) & 21.73 (20.98) & $>$38{,}000\\
ALiBi seed 1 & \textbf{23.13} & \textbf{22.06} (20.99) & 21.85 (21.64) & 21.83 (21.07) & 40{,}558\\
ALiBi seed 2 & \textbf{23.13} & 22.07 (21.03) & 22.71 (22.87) & 22.90 (22.30) & 40{,}619\\
KERPLE seed 1 & 23.32 & 22.20 & 29.35 (43.05) & 40.75 (63.05) & 38{,}918\\
\bottomrule
\end{tabular}
\end{table}

\subsection{Contexts up to 32k tokens}\label{sec:long}
Table~\ref{tab:long} extends the evaluation of the 125M models to 16{,}384 and 32{,}768 tokens, 32 and 64 times the training length. As a check of the smaller test sample we also evaluated the first seeds at 8192 tokens on the same 1M tokens. TWI reaches 41.52 and ALiBi 43.06, the same order and a similar gap as on 2M tokens in Table~\ref{tab:steps}.

With an equal number of steps TWI is ahead of ALiBi with both seeds at both lengths. On the mean of the seeds the advantage is 2.2\% at 16{,}384 tokens and 1.0\% at 32{,}768 tokens and every pairing of seeds favors TWI. At 13M the advantage is 1.1\% and 0.2\%. With equal time the two models are level at 16{,}384 tokens (41.86 against a mean of 41.87 for ALiBi and 41.88 for KERPLE) and at 32{,}768 tokens ALiBi is 1.5\% better. FoX stays about 1\% behind TWI at 16{,}384 tokens and slightly ahead of it at 32{,}768. On the last 512 tokens of a 32{,}768-token window ALiBi and KERPLE are lower than TWI under both criteria. At 64 times the training length the fixed linear penalty of ALiBi thus still uses far context a little better than the learned horizons of TWI, which were trained only on windows of 512 tokens. RoPE and FIRE fail at these lengths, with perplexities between 700 and 1500 for RoPE and between 81 and 125 for FIRE.

\begin{table}[t]
\centering
\caption{Test perplexity of 125M and 13M models at 32 and 64 times the training length (1M FineWeb-Edu test tokens, no interpolation). The last column is the perplexity of the last 512 tokens of each 32{,}768-token window.}
\label{tab:long}
\small
\begin{tabular}{lllrrr}
\toprule
Criterion & Scale & Model & $L=16{,}384$ & 32{,}768 & Last 512\\
\midrule
\multirow{5}{*}{Equal steps} & \multirow{5}{*}{125M} & TWI seed 1 & \textbf{41.89} & \textbf{42.46} & 40.60\\
 & & TWI seed 2 & 42.19 & 42.62 & 40.37\\
 & & ALiBi seed 1 & 43.00 & 42.99 & 39.87\\
 & & ALiBi seed 2 & 42.97 & 42.96 & \textbf{39.53}\\
 & & RoPE & 704.7 & 953.7 & 1409.7\\
\midrule
\multirow{2}{*}{Equal steps} & \multirow{2}{*}{13M} & TWI & \textbf{64.82} & \textbf{65.35} & \textbf{61.13}\\
 & & ALiBi & 65.54 & 65.49 & 61.41\\
\midrule
\multirow{8}{*}{Equal time} & \multirow{8}{*}{125M} & TWI seed 1 & 41.86 & 42.50 & 40.49\\
 & & ALiBi seed 1 & 41.93 & 41.92 & 38.54\\
 & & ALiBi seed 2 & \textbf{41.81} & \textbf{41.81} & \textbf{38.44}\\
 & & KERPLE seed 1 & 41.92 & 42.20 & 39.22\\
 & & KERPLE seed 2 & 41.83 & 42.12 & 38.87\\
 & & FoX & 42.39 & 42.33 & 39.19\\
 & & FIRE & 81.31 & 124.64 & 233.2\\
 & & RoPE & 976.9 & 1485.0 & 2743.5\\
\bottomrule
\end{tabular}
\end{table}

\subsection{Downstream tasks}
Table~\ref{tab:down} gives the zero-shot results of the 350M models and of the first 125M seeds trained with equal steps. At 350M the mean accuracy over the four tasks is 42.42\% for TWI and 42.22\% for ALiBi on the mean of two seeds, which meets the pre-registered rule with a margin. The clearest difference is on LAMBADA, the only task that requires the model to carry a word across a whole paragraph \cite{paperno16}. TWI predicts the last word correctly 1.2 percentage points more often (23.38\% against 22.20\%) and lowers its perplexity from 64.4 to 56.8, by 11.8\%. Both TWI seeds beat both ALiBi seeds on LAMBADA in accuracy and in perplexity. On HellaSwag and PIQA the two models are within 0.6 points of each other. On ARC-Easy TWI is 0.1 points ahead. KERPLE trails both with 41.64\%. With 5153 items the standard error of a single LAMBADA accuracy is about 0.6 points, so the LAMBADA gap of 1.2 points is about twice that error, while the differences on the other three tasks are within one standard error of a single run. At 125M TWI is ahead in mean accuracy (34.39\% against 34.00\%) and again most clearly on LAMBADA, with 11.43\% against 10.05\% and a perplexity of 661 against 827. An additional 350M TWI run with the earlier \texttt{fast} kernels gives 42.10\% and a LAMBADA perplexity of 57.4, so the result does not depend on the kernel.

\begin{table}[t]
\centering
\caption{Zero-shot accuracy (\%) on the full evaluation sets. LAMBADA is reported as accuracy and as perplexity of the last word (lower is better). HellaSwag is given as accuracy and in parentheses as length-normalized accuracy. The mean is taken over the four accuracies.}
\label{tab:down}
\small
\begin{tabular}{lrrrrrr}
\toprule
Model & LAMBADA & LAMBADA ppl & HellaSwag & PIQA & ARC-E & Mean\\
\midrule
TWI 350M seed 1 & \textbf{23.58} & \textbf{56.00} & 29.78 (32.27) & 63.00 & 52.36 & 42.18\\
TWI 350M seed 2 & 23.19 & 57.52 & 29.63 (32.19) & 63.76 & \textbf{54.04} & \textbf{42.66}\\
ALiBi 350M seed 1 & 22.03 & 63.52 & \textbf{29.80} (32.26) & \textbf{63.98} & 53.45 & 42.32\\
ALiBi 350M seed 2 & 22.38 & 65.25 & 29.53 (\textbf{32.80}) & 63.87 & 52.69 & 42.12\\
KERPLE 350M seed 1 & 21.99 & 61.14 & 29.53 (32.18) & 62.79 & 52.27 & 41.64\\
\midrule
TWI 350M, mean & \textbf{23.38} & \textbf{56.76} & \textbf{29.71} (32.23) & 63.38 & \textbf{53.20} & \textbf{42.42}\\
ALiBi 350M, mean & 22.20 & 64.39 & 29.67 (\textbf{32.53}) & \textbf{63.93} & 53.07 & 42.22\\
\midrule
TWI 125M & \textbf{11.43} & \textbf{660.8} & 26.71 (\textbf{27.39}) & 56.64 & \textbf{42.76} & \textbf{34.39}\\
ALiBi 125M & 10.05 & 827.2 & \textbf{26.76} (26.95) & \textbf{57.51} & 41.67 & 34.00\\
\bottomrule
\end{tabular}
\end{table}

\subsection{Passkey retrieval}
\begin{figure}[t]
\centering
\includegraphics[width=\linewidth]{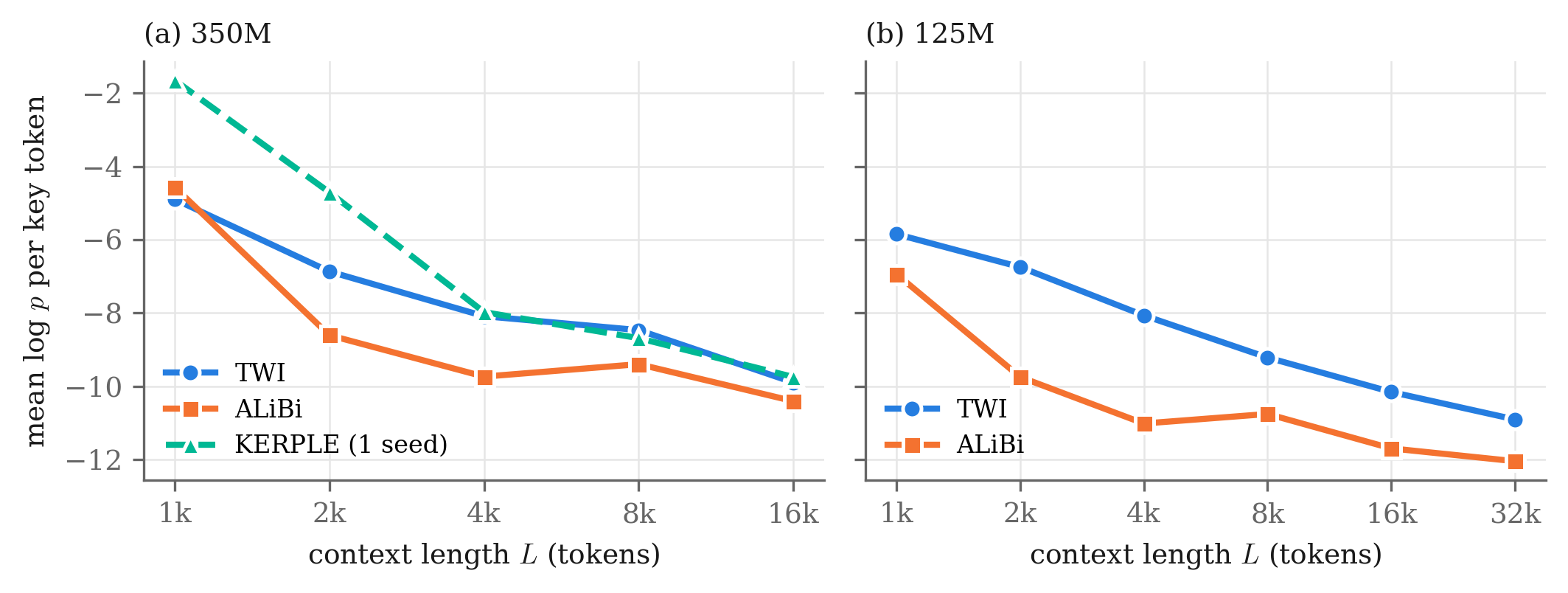}
\caption{Mean log-probability per token of the hidden passkey as a function of context length. (a) 350M models, TWI and ALiBi averaged over two seeds. (b) 125M models trained with equal steps.}
\label{fig:passkey}
\end{figure}

No model of 125M or 350M parameters recovers the key reliably once the context is longer than the training window. The greedy accuracy is zero for TWI and ALiBi at all lengths from 1024 tokens on, apart from single hits of one in twenty. KERPLE finds 9 of 20 keys at 1024 tokens and none beyond. This agrees with reports that exact passkey retrieval emerges only in larger models or after fine-tuning on long sequences \cite{mohtashami23,hsieh24}. The log-probability of the correct key still shows how close each model comes (Table~\ref{tab:passkey} and Figure~\ref{fig:passkey}). At 350M TWI gives the key a higher probability than ALiBi at every length from 2048 to 16{,}384 tokens. The gap is largest at 2048 tokens, 1.74 nats per key token, which means a key token is about 5.7 times more likely under TWI. ALiBi is ahead only at 1024 tokens. At 125M TWI is ahead at every length from 1024 to 32{,}768 tokens, by 1.1 to 3.0 nats per token. KERPLE, which uses a logarithmic penalty that decays slowly with distance, is the best of the three at 350M up to 4096 tokens and at 16{,}384 tokens and TWI is best at 8192 tokens.

The first pass of this test ran out of the 8~GB of GPU memory at 16{,}384 tokens for the 350M models and at 32{,}768 tokens for the 125M models, because the evaluation script kept the logits of every position of the context. We repeated it with a script that computes logits only at the positions of the answer. The keys, depths and metric are identical and the shorter lengths reproduce the first pass, for example $-3.970$ against $-3.968$ for the first 350M TWI seed at 1024 tokens. The evaluation code itself was not changed.

\begin{table}[t]
\centering
\caption{Passkey retrieval. Mean log-probability per token of the correct five-digit key over 20 depths (higher is better). 350M values are means of two seeds, KERPLE has one seed and the 125M models are the first seeds trained with equal steps.}
\label{tab:passkey}
\small
\begin{tabular}{lrrrrr}
\toprule
$L$ & TWI 350M & ALiBi 350M & KERPLE 350M & TWI 125M & ALiBi 125M\\
\midrule
1024 & $-4.90$ & $-4.57$ & $\mathbf{-1.65}$ & $\mathbf{-5.85}$ & $-6.94$\\
2048 & $-6.87$ & $-8.61$ & $\mathbf{-4.71}$ & $\mathbf{-6.75}$ & $-9.75$\\
4096 & $-8.09$ & $-9.74$ & $\mathbf{-7.98}$ & $\mathbf{-8.07}$ & $-11.02$\\
8192 & $\mathbf{-8.47}$ & $-9.40$ & $-8.69$ & $\mathbf{-9.22}$ & $-10.76$\\
16{,}384 & $-9.90$ & $-10.41$ & $\mathbf{-9.75}$ & $\mathbf{-10.16}$ & $-11.70$\\
32{,}768 & -- & -- & -- & $\mathbf{-10.91}$ & $-12.05$\\
\bottomrule
\end{tabular}
\end{table}

\subsection{What the resonators learn}
\begin{figure}[t]
\centering
\includegraphics[width=\linewidth]{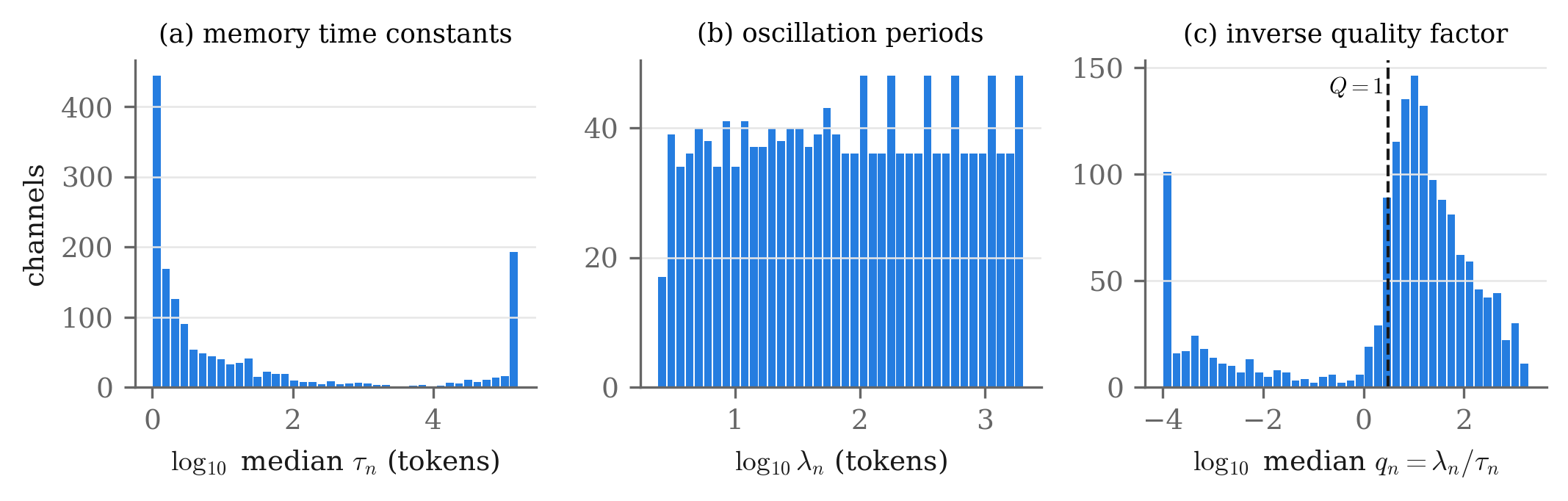}
\caption{Learned resonator parameters of the 125M TWI model over 1536 channels. (a) Median memory time. (b) Period. (c) Inverse quality factor $q=\lambda/\tau$. Channels left of the dashed line have $Q>1$.}
\label{fig:dyn}
\end{figure}

We recorded $\tau_n(t)$, $\lambda_n$ and the attention horizons of the trained 125M model (seed 1) on four test sequences of 2048 tokens, which gives 1536 resonator channels and 144 heads. The distributions are shown in Figure~\ref{fig:dyn}.

The memory times split into two groups. Half of the channels have a median $\tau$ below 2.7 tokens and act as short filters, while 34.8\% have a median above 10, 21.7\% above 100 and 19.2\% above 512. About one channel in ten sits at the clamp of $1.6\times10^5$ tokens and acts as an almost perfect accumulator. The periods remain spread over their whole range (median 79 tokens, 10th and 90th percentiles 5.3 and 1105). The quality factor has a median $q=\lambda/\tau$ of 11.1, but 25.7\% of the channels have $Q>1$ and behave as genuine resonators. The time constants respond strongly to the input. The median coefficient of variation of $\tau_n(t)$ over tokens is 1.99 and the 90th percentile is 5.03. Per layer, the median $\tau$ is longest in the middle of the network (between 2.8 and 6.4 tokens in layers 2 to 8) and shortest at both ends (1.1 to 1.4 tokens in layers 0, 9, 10 and 11).

The attention horizons of each layer cover roughly two to 2048 tokens in an approximately geometric progression, as in Figure~\ref{fig:penalties}b. The longest horizons stay close to their initial values, while the short ones move. The model thus keeps both very local heads and heads that see the whole window. It also decides per token how sharp the local heads are.

\subsection{Cost}\label{sec:cost}
\begin{figure}[t]
\centering
\includegraphics[width=0.75\linewidth]{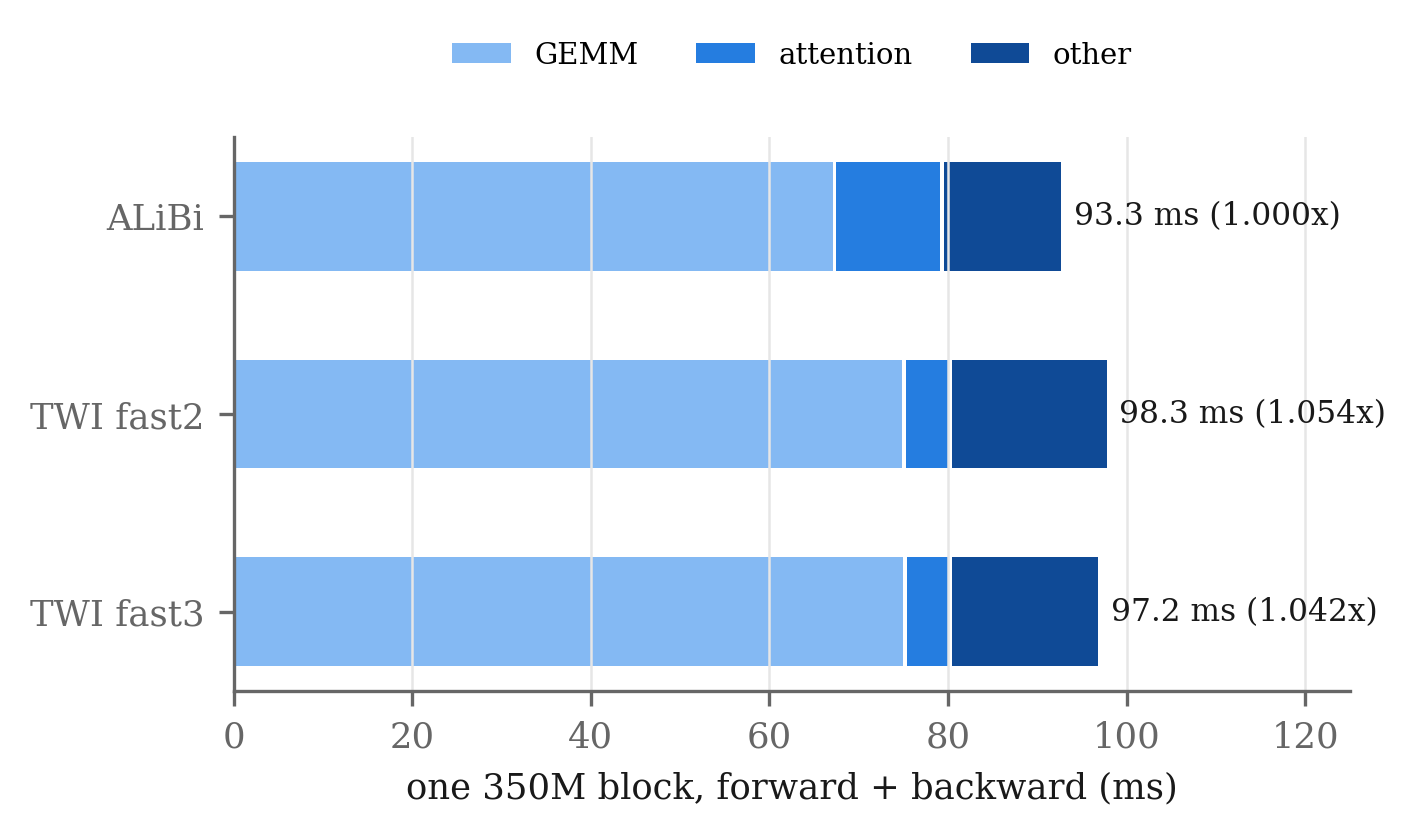}
\caption{Time of one 350M block (forward and backward, batch $64\times512$) on the RTX 3070, split into matrix multiplications, attention and other operations.}
\label{fig:cost}
\end{figure}

Figure~\ref{fig:cost} breaks down the time of one 350M block, forward and backward, for a batch of $64\times512$ tokens on the RTX 3070. The resonator adds matrix multiplications (75.4 against 67.5~ms) and elementwise work, but the attention itself is faster (5.1 against 12.0~ms) because TWI uses the plain causal kernel while ALiBi needs a bias. A \texttt{fast3} block costs 1.042 times an ALiBi block on the RTX 3070 and 1.082 times on the A100, where matrix multiplications are relatively cheaper. In real training at 350M the ratio was 1.053 (677 against 643~s per 1000 steps). The first implementation (\texttt{fast}) cost 1.10 times an ALiBi block. Our ALiBi passes its bias to the PyTorch attention function, which has no fused kernel for an additive bias. Dedicated kernels that build the ALiBi bias inside FlashAttention exist \cite{dao24}. If the attention of ALiBi were as fast as that of TWI, a \texttt{fast3} block would cost at most 1.125 times an ALiBi block on the RTX 3070. The equal-steps comparisons do not depend on this. The equal-time comparisons would give TWI up to about 8\% fewer steps relative to ALiBi than in our runs. This would reduce the equal-time margins reported here by an amount we have not measured.

\noindent\textbf{Generation.} We also measured token-by-token generation with a key-value cache at 125M on the RTX 3070 in bfloat16, each model in its fastest variant. The TWI path fuses the projections, compiles the parts before and after attention and advances the resonator in one Triton kernel. It reproduces the outputs of the full forward pass in fp32. The extended TWI reaches 85 to 92\% of the throughput of RoPE with one sequence (224 to 257 against 249 to 284 tokens per second at contexts of 512 to 8192) and 94 to 96\% with batches of 8 or 32 sequences at a context of 2048. It is not faster than RoPE.

\subsection{Ablations}\label{sec:abl}
Two early ablations shaped the final design. The first concerns AC coupling. Without mean removal the state covariance of a 13M model reached a condition number of about $10^9$. Coupling through the moving average alone cost about 20\% in perplexity (Section~\ref{sec:norm}). The second concerns where order enters. A hybrid at 125M that placed phase-coherent attention only in every second block and used attention without positional encoding in the others extrapolated poorly, with 44.23, 42.59, 43.31 and 44.29 at 512, 1024, 4096 and 8192 tokens against 45.00, 42.97, 41.99 and 41.85 for ALiBi. With phase-coherent attention in every block, as in the final model, the long-context perplexity falls below ALiBi.

The pre-registered ablations then removed one component at a time from the final model. Each variant was trained with exactly the recipe of the equal-steps comparison (13{,}500 steps at 13M, 11{,}000 at 31M) and compared with the full model of Table~\ref{tab:steps}. The variants are:
\begin{itemize}
\item \emph{no phase}, $\omega_n=0$ in \eqref{eq:rec}, so the resonators become real leaky integrators with the same input-dependent memory.
\item \emph{no horizon}, without the term $-(t-s)/\tau_{\att}$ in \eqref{eq:score}, so every head is free.
\item \emph{token-independent $\tau$}, $\mathbf{w}_\tau=\mathbf{0}$ in \eqref{eq:tau}, so each channel keeps a learned but fixed memory time.
\item \emph{no state in $q,k$}, $A_q=A_k=0$ in \eqref{eq:qk}, so queries and keys are built from the hidden vector alone.
\item \emph{no free head}, a horizon also in head $j=0$.
\item \emph{resonator + ALiBi}, the full resonator bank followed by ordinary ALiBi attention instead of phase-coherent attention.
\end{itemize}
The last variant is a recurrence-plus-attention hybrid in the spirit of Griffin and Jamba \cite{de24griffin,lieber24}. It has 13{,}145{,}088 non-embedding parameters, 0.4\% more than TWI, so the size difference favors the control. It tests whether any recurrent layer in front of a good extrapolating attention would give the same result.

\begin{table}[t]
\centering
\caption{Pre-registered ablations at an equal number of steps on FineWeb-Edu. Test perplexity at 512 and 8192 tokens. The second seed at 13M is compared with the first seed of the full model, which was not retrained.}
\label{tab:abl}
\small
\begin{tabular}{lrrrrrr}
\toprule
 & \multicolumn{2}{c}{13M seed 1} & \multicolumn{2}{c}{13M seed 2} & \multicolumn{2}{c}{31M seed 1}\\
\cmidrule(lr){2-3}\cmidrule(lr){4-5}\cmidrule(lr){6-7}
Variant & 512 & 8192 & 512 & 8192 & 512 & 8192\\
\midrule
Full TWI & \textbf{67.50} & 64.98 & -- & -- & \textbf{64.13} & \textbf{60.41}\\
No phase & 69.62 & 77.17 & 69.44 & 77.84 & 66.36 & 68.63\\
No horizon & 68.57 & 96.63 & -- & -- & -- & --\\
Token-independent $\tau$ & 69.13 & 66.09 & -- & -- & -- & --\\
No state in $q,k$ & 69.00 & 65.21 & 68.93 & 64.80 & 65.36 & 60.72\\
No free head & 67.90 & \textbf{63.74} & -- & -- & -- & --\\
Resonator + ALiBi & 70.30 & 65.44 & 69.79 & 65.80 & 67.17 & 63.00\\
\midrule
ALiBi & 71.52 & 66.27 & -- & -- & 67.81 & 62.89\\
\bottomrule
\end{tabular}
\end{table}

\begin{figure}[t]
\centering
\includegraphics[width=\linewidth]{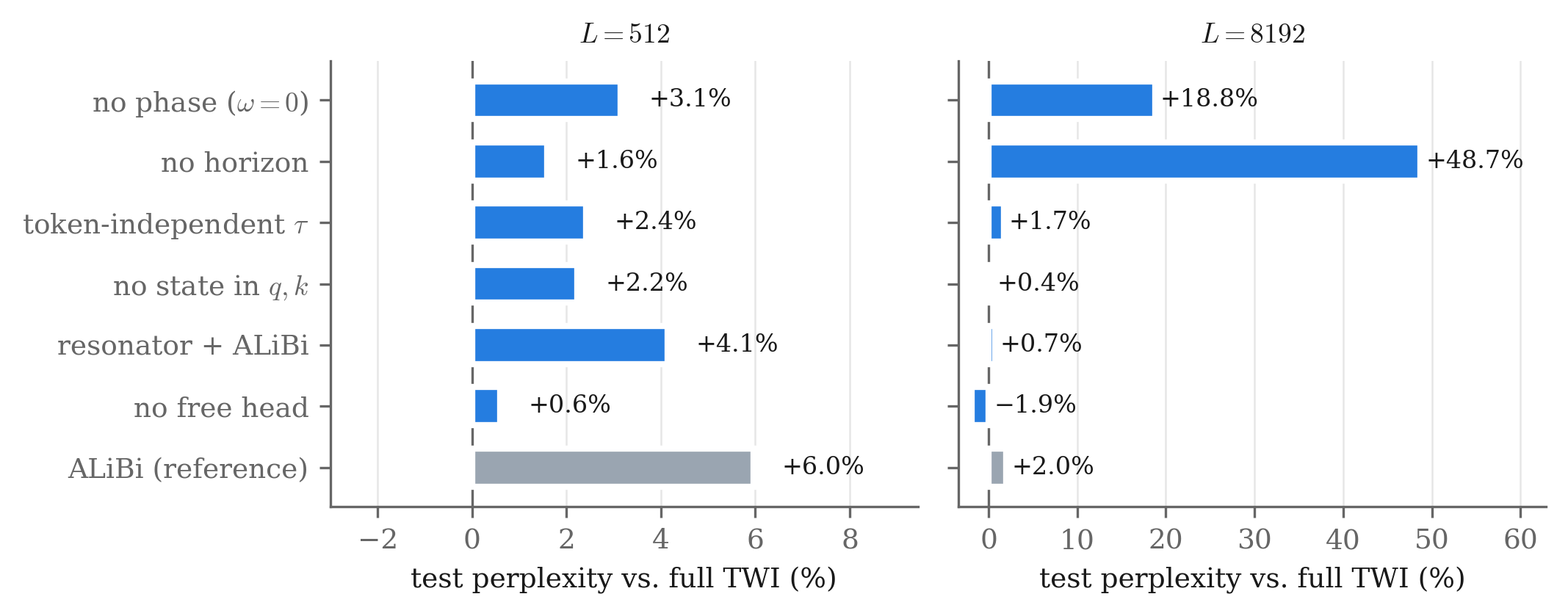}
\caption{Change of test perplexity when one component is removed from the 13M model (seed 1, 13{,}500 steps). Positive values mean the variant is worse than full TWI. ALiBi is shown for reference.}
\label{fig:abl}
\end{figure}

Table~\ref{tab:abl} and Figure~\ref{fig:abl} give the results. Removing the phase hurts at every length and in every run. The variant is 3.1\% worse at 512 tokens and 18.8\% worse at 8192 tokens at 13M, 2.9\% and 19.8\% worse with the second seed and 3.5\% and 13.6\% worse at 31M. Real leaky integrators with the same token-dependent memory therefore do not replace the rotating phase. The phase matters most exactly where positional information is needed, beyond the training length. Removing the horizon costs only 1.6\% at 512 tokens but makes the model fall apart beyond it, with 96.63 at 8192 tokens, 48.7\% worse than the full model. The two mechanisms are complementary. The horizon gives each query a sense of scale and the phase tells the heads how far back a token lies inside that scale. A memory time that does not depend on the token costs 2.4\% and 1.7\%, so content-dependent forgetting contributes at both lengths. Taking the resonator state out of the queries and keys costs 2.2\% at 512 tokens at 13M and 1.9\% at 31M, while at 8192 tokens its effect is small and not consistent (between $-0.3\%$ and $+0.5\%$ across the three runs).

The control with the resonator in front of ALiBi attention is 4.1\% worse than TWI at 512 tokens at 13M, 3.4\% with the second seed and 4.7\% at 31M. At 8192 tokens it is 0.7\%, 1.3\% and 4.3\% worse. The control does improve on plain ALiBi at 13M, but at 512 tokens it closes less than a third of the gap between ALiBi and TWI (70.30 against 71.52 and 67.50) and at 8192 tokens at 31M it is slightly worse than ALiBi (63.00 against 62.89). Adding a recurrent layer to an extrapolating Transformer therefore does not explain the result. Among the variants we tested, the full gain appears when the phase of the recurrent state reaches an attention layer whose horizon the query chooses. By the pre-registered rule the phase, the horizon and the token-dependent memory time each pass at both lengths. The resonator-plus-ALiBi control is worse than TWI in all six measurements and passes the 1\% threshold in five of them. The state in the queries and keys passes at 512 tokens only.

Only one variant improves on the full model. Without a free head the model is 0.6\% worse at 512 tokens and 1.9\% better at 8192 tokens. This was measured with one seed and is within the range where seed variation matters, but it suggests that the free head, which we added to let one head see the whole window, is not needed for extrapolation and may even slightly hurt it.

\subsection{Write-and-hold channels and sharpness at 125M}\label{sec:ext}
Table~\ref{tab:ext} reports the extensions of Section~\ref{sec:latch} with the recipe of the equal-steps comparison (30{,}000 steps). As a control we gave the sharpness term to ALiBi as well. We also trained our implementation of GAPE \cite{ali26gape}. The full extended model is 5.4 to 6.8\% below ALiBi on the mean of two seeds and at least 6.5\% and 5.0\% below it at 512 and 8192 tokens in the least favorable pairing of seeds. The sharpness term does not help ALiBi, which ends slightly worse with it, so the extended model is 7.4 to 7.5\% below ALiBi with the same term. The write-and-hold channels alone account for 1.8 to 2.9\% of the improvement over the first version. The sharpness term adds to it up to 4096 tokens and not at 8192 tokens. Sharpness without write-and-hold channels lowers the perplexity of the first version by only 0.6 to 1.2\%, so the channels carry the larger part of the gain.

\begin{table}[t]
\centering
\caption{125M models after 30{,}000 steps on FineWeb-Edu. Test perplexity, mean of two seeds where two exist.}
\label{tab:ext}
\small
\begin{tabular}{lrrrr}
\toprule
Model & $L=512$ & 1024 & 4096 & 8192\\
\midrule
ALiBi & 46.52 & 44.47 & 43.44 & 43.28\\
ALiBi + sharpness & 46.92 & 44.78 & 44.00 & 44.23\\
GAPE (seed 1) & 45.47 & 43.47 & 42.35 & 42.27\\
TWI & 44.56 & 42.73 & 42.01 & 42.12\\
TWI + sharpness & 44.16 & 42.21 & 41.50 & 41.88\\
TWI + write-and-hold & 43.76 & 41.86 & 40.96 & \textbf{40.91}\\
TWI + write-and-hold + sharpness & \textbf{43.45} & \textbf{41.44} & \textbf{40.69} & 40.95\\
\bottomrule
\end{tabular}
\end{table}

The passkey test of Section~\ref{sec:setup} separates the models more clearly than perplexity (Table~\ref{tab:extpk}). The extended model assigns the hidden key the highest mean log-probability at every length on the mean of the seeds. Exact retrieval stays rare beyond the training length for all models and the two seeds of the extended model differ considerably from 4096 tokens on, so we read these values as evidence about probability and not yet about accuracy.

\begin{table}[t]
\centering
\caption{Passkey test at 125M. Mean log-probability per token of the correct key, higher is better. Mean of two seeds where two exist.}
\label{tab:extpk}
\small
\begin{tabular}{lrrrrrr}
\toprule
Model & 1024 & 2048 & 4096 & 8192 & 16{,}384 & 32{,}768\\
\midrule
ALiBi & $-6.28$ & $-9.68$ & $-10.03$ & $-11.12$ & $-11.60$ & $-11.28$\\
ALiBi + sharpness & $-6.22$ & $-8.91$ & $-9.88$ & $-11.26$ & $-11.56$ & $-11.41$\\
GAPE (seed 1) & $-6.84$ & $-9.25$ & $-10.05$ & $-11.18$ & $-11.66$ & $-11.56$\\
TWI & $-5.64$ & $-6.95$ & $-8.04$ & $-9.31$ & $-10.19$ & $-10.26$\\
TWI + sharpness & $-4.12$ & $-4.87$ & $-6.16$ & $-8.35$ & $-9.16$ & $-9.50$\\
TWI + write-and-hold & $-5.56$ & $-7.06$ & $-7.85$ & $-9.59$ & $-10.42$ & $-10.25$\\
TWI + write-and-hold + sharpness & $\mathbf{-3.30}$ & $\mathbf{-4.79}$ & $\mathbf{-6.15}$ & $\mathbf{-8.20}$ & $\mathbf{-9.49}$ & $\mathbf{-9.75}$\\
\bottomrule
\end{tabular}
\end{table}

The remaining comparisons repeat the earlier experiments with the extended model (Table~\ref{tab:extscale}). With equal time, 12{,}600~s on the RTX 3070, the extended model at 125M completes about 30{,}750 steps and is 3.1 to 4.6\% below ALiBi. With equal steps it is below ALiBi at every length at 13M and at 31M, by 3.8 to 8.7\%. On WikiText-103 with 2000~s it is 3.6 to 6.2\% below ALiBi. In each of these settings it is also below the first version of TWI.

\begin{table}[t]
\centering
\caption{The extended model in the settings of the first comparison. Test perplexity, mean of two seeds where two exist. The 13M and 31M baselines of the equal-steps rows have one seed, as has the extended model at 31M.}
\label{tab:extscale}
\small
\begin{tabular}{llrrrr}
\toprule
Setting & Model & $L=512$ & 1024 & 4096 & 8192\\
\midrule
\multirow{3}{*}{125M, equal time} & ALiBi & 45.29 & 43.29 & 42.33 & 42.18\\
 & TWI & 44.23 & 42.43 & 41.77 & 41.89\\
 & TWI extended & \textbf{43.30} & \textbf{41.30} & \textbf{40.56} & \textbf{40.86}\\
\midrule
\multirow{3}{*}{13M, equal steps} & ALiBi & 71.52 & 68.55 & 66.58 & 66.27\\
 & TWI & 67.50 & 64.85 & 64.44 & 64.98\\
 & TWI extended & \textbf{66.13} & \textbf{63.32} & \textbf{62.94} & \textbf{63.72}\\
\midrule
\multirow{3}{*}{31M, equal steps} & ALiBi & 67.81 & 64.97 & 63.17 & 62.89\\
 & TWI & 64.13 & 61.49 & 60.21 & 60.41\\
 & TWI extended & \textbf{62.17} & \textbf{59.30} & \textbf{57.91} & \textbf{58.15}\\
\midrule
\multirow{3}{*}{WikiText-103, 13M, equal time} & ALiBi & 40.77 & 38.82 & 37.28 & 36.89\\
 & TWI & 39.17 & 37.41 & 36.46 & 36.33\\
 & TWI extended & \textbf{38.33} & \textbf{36.43} & \textbf{35.55} & \textbf{35.58}\\
\bottomrule
\end{tabular}
\end{table}

The extended model keeps its lead far beyond the training length (Table~\ref{tab:extlong}). At 32{,}768 tokens, 64 times the training length, it is 3.7\% below ALiBi on the mean of two seeds, while the first version of TWI is 1.0\% below.

\begin{table}[t]
\centering
\caption{125M models after 30{,}000 steps at long contexts, 1M test tokens, mean of two seeds.}
\label{tab:extlong}
\small
\begin{tabular}{lrrr}
\toprule
Model & $L=8192$ & 16{,}384 & 32{,}768\\
\midrule
ALiBi & 43.04 & 42.99 & 42.98\\
TWI & 41.73 & 42.04 & 42.54\\
TWI + write-and-hold + sharpness & 40.43 & 40.84 & 41.39\\
\bottomrule
\end{tabular}
\end{table}

To measure the uncertainty that comes from the choice of test text we resampled the non-overlapping test windows 10{,}000 times, each time with the same windows for both models. Against ALiBi with the same seed the extended model is better by 6.5\% (95\% interval 6.3 to 6.6\%) and 6.7\% (6.6 to 6.9\%) at 512 tokens and by 5.1\% (4.6 to 5.6\%) and 5.7\% (5.2 to 6.3\%) at 8192 tokens, for seeds 1 and 2. For the first version of TWI the corresponding values are 4.6\% and 3.9\% at 512 tokens and 3.2\% and 2.2\% at 8192 tokens and none of the four intervals includes zero. These intervals describe the variation over test text and not over training runs.

\subsection{One billion parameters}\label{sec:1b}
We trained four models of about $1.01\times10^{9}$ non-embedding parameters, namely TWI with both extensions, TWI without them, ALiBi and RoPE, the last one also evaluated with YaRN. All have width 2048, 18 layers and 32 heads. TWI uses $N=128$ and $d_c=30$. Each model was trained once for 55{,}500 steps of 128 sequences of 512 tokens (3.64B tokens, 3.6 tokens per parameter) on one A100 with 80~GB of memory, with a peak learning rate of $6\times10^{-4}$ and a warmup of 2000 steps. The design of the extensions was fixed before these runs started. Table~\ref{tab:billion} and Table~\ref{tab:billionpk} give the results.

\begin{table}[t]
\centering
\caption{Models of one billion parameters after 55{,}500 steps on FineWeb-Edu. Test perplexity on 2M tokens, one seed.}
\label{tab:billion}
\small
\begin{tabular}{lrrrrr}
\toprule
Model & $L=512$ & 1024 & 4096 & 8192 & 16{,}384\\
\midrule
RoPE & \textbf{17.09} & 44.55 & 1005 & 2510 & 4014\\
RoPE + YaRN & -- & \textbf{16.43} & 17.65 & 19.44 & 22.69\\
ALiBi & 17.37 & 16.52 & 16.41 & 16.42 & \textbf{16.43}\\
TWI & 17.31 & 16.57 & 16.41 & 16.42 & 16.46\\
TWI extended & 17.29 & 16.44 & \textbf{16.20} & \textbf{16.30} & 16.48\\
\bottomrule
\end{tabular}
\end{table}

\begin{table}[t]
\centering
\caption{Passkey test at one billion parameters. Correct keys out of 20 depths with the mean log-probability per token of the correct key in parentheses.}
\label{tab:billionpk}
\footnotesize
\begin{tabular}{rrrrr}
\toprule
$L$ & RoPE + YaRN & ALiBi & TWI & TWI extended\\
\midrule
512 & 20 ($-0.65$) & 11 ($-0.80$) & 20 ($-0.45$) & 14 ($-0.61$)\\
1024 & 19 ($-0.75$) & 2 ($-5.35$) & 1 ($-5.92$) & 2 ($-2.74$)\\
2048 & 20 ($-0.91$) & 1 ($-8.25$) & 0 ($-6.23$) & 1 ($-6.02$)\\
4096 & 17 ($-1.03$) & 0 ($-8.86$) & 0 ($-7.74$) & 0 ($-7.34$)\\
8192 & 9 ($-1.32$) & 0 ($-9.75$) & 0 ($-8.51$) & 1 ($-8.49$)\\
16{,}384 & 11 ($-1.70$) & 0 ($-9.91$) & 0 ($-8.54$) & 0 ($-8.93$)\\
32{,}768 & 11 ($-1.75$) & 0 ($-9.99$) & 0 ($-8.80$) & 0 ($-8.88$)\\
65{,}536 & 6 ($-2.22$) & 0 ($-10.77$) & 0 ($-9.95$) & 0 ($-10.08$)\\
\bottomrule
\end{tabular}
\end{table}

At 512 tokens RoPE has the lowest perplexity and the other three models are 1.2 to 1.6\% behind it. Without rescaling RoPE fails beyond the training length. With YaRN it stays level with the best model at 1024 tokens and then loses steadily. ALiBi and both versions of TWI stay nearly flat up to 16{,}384 tokens, 32 times the training length. The extended model is the best at 4096 and 8192 tokens, 1.3 and 0.7\% below ALiBi. At 16{,}384 tokens it is 0.3\% above ALiBi. The version of TWI without the extensions is level with ALiBi at every length. The margins between ALiBi and the two TWI models are small and come from a single training run of each, so we do not regard them as established.

The passkey test gives a different order. RoPE with YaRN retrieves at least 17 of 20 keys up to 4096 tokens and still 6 of 20 at 65{,}536 tokens. The other three models retrieve almost no key beyond the training length. The extended model gives the key a higher probability than ALiBi at every length. It is ahead of the version without extensions from 1024 to 8192 tokens and behind it from 16{,}384 tokens on and at 512 tokens, where it retrieves 14 keys against 20. The clear gain of the extensions in this test at 125M (Table~\ref{tab:extpk}) did not carry over to one billion parameters. A low perplexity on long inputs therefore does not imply that a single fact can be retrieved from them.

\section{Discussion}\label{sec:discussion}

The answer to RQ1 is positive for the sizes we could train long enough. At 13M, 31M and 125M a decoder without positional embeddings has lower perplexity than every baseline from 512 to 4096 tokens and is the best or close to the best at 8192 tokens. The answer to RQ2 is that the criterion changes the size of the effect but not its sign at these scales. Equal steps give 4 to 6\% at 512 tokens, equal time about half of that, because TWI pays 4 to 8\% more per step.

RQ3 has the more interesting answer. The advantage depends on the training budget per parameter far more than on size. Below about two tokens per parameter ALiBi learns faster, above that TWI catches up and then pulls ahead. We think the reason is that ALiBi starts with a good prior, because a fixed recency bias is right from the first step. TWI has to learn which channels should remember and which should forget. That takes data. Our 350M run sits at about 3.6 tokens per parameter, which is above the crossover but still far below the 20 tokens per parameter that compute-optimal training would use \cite{hoffmann22}. At that budget the two models are within 0.5\% of each other at short lengths and TWI is 2.5 to 2.9\% ahead beyond the training length. At one billion parameters and the same ratio of tokens to parameters the first version of TWI is level with ALiBi inside and beyond the training length, so the margin seen beyond it at 350M did not grow with size. Whether more data would change this, as it did at the smaller sizes, is the main open question of this work.

RQ4 shows that the model uses the freedom it was given. The memory times are bimodal. A large group of short channels behaves like the local filters of a convolution. A smaller group holds information for hundreds or thousands of tokens. Long-memory channels are where the energy normalization and the AC coupling matter, since without them these are exactly the channels that blow up. A quarter of the channels stay underdamped, so the phase term in \eqref{eq:impulse} is used and not only the decay. The strong input-dependence of $\tau$ supports the view that the resonator acts as a learned, content-gated memory and not as a fixed filter bank.

RQ5 is answered by the ablations. The rotating phase is the component that the model cannot do without beyond the training length. Turning the resonators into real leaky integrators with the same token-dependent memory makes perplexity at 8192 tokens 13.6 to 19.8\% worse, more than the whole gap between ALiBi and TWI. The learned horizon is equally necessary and the two act together, one setting the scale of each query and the other measuring distance inside it. The resonator-plus-ALiBi control shows that the gain is not a generic effect of putting a recurrent layer in front of attention. That control has slightly more parameters than TWI and the same recurrence, yet it recovers less than a third of the gap to TWI at 512 tokens at 13M and loses to ALiBi at 8192 tokens at 31M. What matters is that the phase reaches an attention layer with a query-dependent horizon. Feeding the state directly into the queries and keys adds about 2\% inside the training length, while beyond it the phase that reaches attention through the residual stream is enough at these scales.

RQ6 has a positive answer for language understanding and a partial one for retrieval. On downstream tasks the 350M models are equal on average and TWI is clearly better on LAMBADA, the task that depends most on long-range context inside a paragraph. In the passkey test no model of this size retrieves the key, but TWI assigns it a higher probability than ALiBi at every length beyond 1024 tokens at 350M and at every length at 125M, up to 64 times the training length. The resonator state therefore carries information about a single token across thousands of positions better than a fixed linear penalty does. The models of one billion parameters (Section~\ref{sec:1b}) limit this answer. Exact retrieval beyond the training length appears there with RoPE and YaRN but not with TWI or ALiBi, so the higher probability that TWI gives to the key at smaller sizes did not turn into accuracy.

Compared with FoX, the closest content-dependent baseline, TWI is clearly better at short and medium lengths at 125M and loses only at 8192 tokens at 13M. FoX applies its gate to every pair of tokens through a cumulative sum, while TWI uses a linear penalty with a query-dependent slope and leaves the rest to the phases of the resonator state. The linear form is what allows the exact embedding of Section~\ref{sec:embed}, so TWI runs on the fastest available attention kernel without a custom score function \cite{dong24flex}.

There are practical consequences as well. TWI trains on short sequences and evaluates on sequences 16 to 64 times longer without interpolation, rescaling or fine-tuning, which is the property that made ALiBi attractive \cite{press22}. It adds no position-dependent tensors to the cache. The resonator state could also serve as a compact summary in streaming use, although we did not test this.

\section{Limitations}\label{sec:limits}

The largest models have one billion parameters and were trained once each at 3.6 tokens per parameter, far below a compute-optimal budget. Their differences of about 1\% may lie within the variation between training runs. We cannot say how TWI behaves at larger sizes or budgets. At one billion parameters TWI does not retrieve the passkey beyond the training length while RoPE with YaRN does. Perplexity at long lengths can hide failures of retrieval \cite{liu24lost,hsieh24}. Our passkey test shows that at 125M and 350M neither TWI nor ALiBi retrieves the key reliably beyond the training length, so the advantage of TWI over ALiBi there is measured in probability and not in accuracy. We did not run the full RULER suite \cite{hsieh24}. At 64 times the training length and equal time ALiBi is 1.5\% better than TWI. On the last 512 tokens of such windows ALiBi and KERPLE are better under both criteria. The learned horizons were trained on 512-token windows only and training on longer sequences may change this, but we have not tested it. Equal-time results at 32{,}768 tokens exist for one TWI seed only. Most ablations were run with one seed at 13M. Only the phase, the state in the queries and keys and the resonator-plus-ALiBi control were repeated with a second seed and at 31M. The second seed at 13M was compared with the first seed of the full model. The extensions of Section~\ref{sec:latch} were designed after the first version of this work and were chosen by test perplexity at 125M among several candidate changes. A per-head importance score was neutral, a per-token frequency made long contexts worse and a phase-coherence score did not replicate with a second seed. The 125M numbers of the extended model are therefore optimistic as an estimate and are not pre-registered in the way described in Section~\ref{sec:setup}. The one-billion-parameter comparison is the confirmation on a model that played no part in the choice, although it uses the same test split. PaTH and NAPE, two recent content-dependent schemes, were not trained. The fraction of write-and-hold channels was fixed at one eighth and was not varied. The hybrid control pairs the TWI resonator with ALiBi attention. Hybrids with other recurrent layers such as Mamba \cite{gu24mamba} or the gated recurrence of Griffin \cite{de24griffin} were not trained. FoX was run in its basic form and its stronger variant with additional components was not tested \cite{lin25fox}. FoX, FIRE and RoPE with YaRN were not trained at 350M. The main comparisons use two seeds per model and the 31M comparison one seed, so we report the spread between seeds and give no confidence intervals over training runs. The intervals of Section~\ref{sec:ext} cover the choice of test text only. The learning-rate sweep covered only TWI and ALiBi. The other baselines used the shared rate of $10^{-3}$, which may not be their best. Baselines were run with our own implementations inside a shared code base so that only the attention differs. Official implementations might use different initializations, such as the random initialization of KERPLE. FIRE and KERPLE at 350M did not reach the quality reported by their authors in our setting. We do not claim that they cannot. The training-time batch mean of Section~\ref{sec:norm} lets each token see a $1/(BT)$-weighted average of the batch, including later tokens. The effect is tiny and absent at evaluation, but a causal alternative would be cleaner. Finally, wall-clock comparisons depend on the hardware and on how well each model is optimized. We gave every model the fastest kernel in our code base, but our ALiBi did not use a fused bias kernel (Section~\ref{sec:cost}) and the ratios in Figure~\ref{fig:cost} will differ on other GPUs.

\section{Conclusion}\label{sec:conclusion}

We have shown that a language model can learn word order without positional embeddings when each block contains a bank of damped complex resonators with token-dependent memory and an attention layer that reads the amplitude and phase of their states. Two simple corrections, energy normalization and AC coupling, make the recurrence stable over memory times from one token to more than $10^5$. The input-dependent distance horizon of the attention can be folded exactly into the dot product, so the model trains with an unmodified FlashAttention kernel at a cost 4 to 8\% above ALiBi. In pre-registered comparisons with two criteria TWI achieved the lowest perplexity at 13M, 31M and 125M at every evaluated length up to 16 times the training length, with the exception of FoX at 8192 tokens at 13M. At 350M with equal time it is within 0.5\% of ALiBi inside the training length and 2.5 to 2.9\% better beyond it, averaged over two seeds. The benefit appears once a model has seen about two tokens per parameter. Pre-registered ablations identify the resonator phase and the query-dependent horizon as the main sources of the advantage. Feeding the resonator state directly into queries and keys adds a further gain inside the training length, while beyond it its effect is small at the scales we evaluated. It does not come from adding a recurrent layer as such. At 125M with equal steps TWI remains ahead of ALiBi with both seeds at 32 and 64 times the training length. At 350M it matches ALiBi on zero-shot downstream tasks, lowers LAMBADA perplexity by 11.8\% and gives a passkey hidden far back in the context a higher probability than ALiBi at every length beyond 1024 tokens.

Future work will extend training to compute-optimal budgets and larger models, repeat the passkey and retrieval evaluation at a size where exact retrieval becomes possible, replace the batch mean by a strictly causal estimate and study whether the resonator state can shorten the key-value cache in streaming inference. Two extensions, write-and-hold channels and length-aware sharpness, lower perplexity at 125M by a further 2.5 to 3.2\%. At one billion parameters, with one run per model, the extended model has the lowest perplexity at 4096 and 8192 tokens and is level with ALiBi at 16{,}384 tokens. It holds its quality far better than RoPE with YaRN on long inputs. It does not retrieve a hidden passkey from them, which RoPE with YaRN does in part, and this is the most important open problem of the architecture.

\section*{Data and code availability}
The source code of TWI and of all baselines, the configuration files, the Triton kernels with their unit tests, the laboratory log with the pre-registrations and SHA-256 hashes of the first version, the training logs and the raw evaluation outputs are available at \repo. The code of the extensions of Section~\ref{sec:latch} and the logs and outputs of Section~\ref{sec:1b} are in the same repository. The repository also contains the scripts that reproduce the figures of the first version from the logs. FineWeb-Edu \cite{penedo24} and WikiText-103 \cite{merity17} are publicly available. The repository lists the exact shards and token counts used for training, validation and testing.

\section*{Author contributions}
D.~Dodi\'{c} conceived the TWI architecture, its mathematical formulation and the exact attention embedding, designed the experiments and wrote the paper. S.~Jovkovi\'{c} ran experiments, maintained the training servers and contributed to testing and writing. D.~Blagojevi\'{c} checked the evaluation pipeline against the reported results, reviewed the related literature and revised the manuscript.

\section*{Conflict of interest}
The authors declare no conflict of interest.

\end{document}